\pdfoutput=1
\documentclass[11pt]{article}
\usepackage[preprint]{acl}

\usepackage{times}
\usepackage{latexsym}
\usepackage[T1]{fontenc}
\usepackage[utf8]{inputenc}
\usepackage{microtype}
\usepackage{inconsolata}
\usepackage{graphicx}

\usepackage{amsmath}
\usepackage{amssymb}
\usepackage{booktabs}
\usepackage{multirow}
\usepackage{enumitem}
\usepackage{xcolor}
\usepackage{subcaption}
\usepackage{placeins}
\usepackage{array}
\usepackage{colortbl}
\definecolor{tablepos}{HTML}{CFE3F1}
\definecolor{tableneg}{HTML}{FBD3C2}
\usepackage{url}
\usepackage{cleveref}
\crefname{figure}{Figure}{Figures}
\Crefname{figure}{Figure}{Figures}
\crefname{table}{Table}{Tables}
\Crefname{table}{Table}{Tables}
\crefname{subfigure}{Figure}{Figures}
\Crefname{subfigure}{Figure}{Figures}

\crefformat{section}{\S#2#1#3}
\Crefformat{section}{\S#2#1#3}
\crefrangeformat{section}{\S#3#1#4 to~\S#5#2#6}
\Crefrangeformat{section}{\S#3#1#4 to~\S#5#2#6}
\crefmultiformat{section}{\S#2#1#3}{ and~\S#2#1#3}{, \S#2#1#3}{, and~\S#2#1#3}
\Crefmultiformat{section}{\S#2#1#3}{ and~\S#2#1#3}{, \S#2#1#3}{, and~\S#2#1#3}
\crefformat{subsection}{\S#2#1#3}
\Crefformat{subsection}{\S#2#1#3}
\crefrangeformat{subsection}{\S#3#1#4 to~\S#5#2#6}
\Crefrangeformat{subsection}{\S#3#1#4 to~\S#5#2#6}
\crefmultiformat{subsection}{\S#2#1#3}{ and~\S#2#1#3}{, \S#2#1#3}{, and~\S#2#1#3}
\Crefmultiformat{subsection}{\S#2#1#3}{ and~\S#2#1#3}{, \S#2#1#3}{, and~\S#2#1#3}
\crefformat{subsubsection}{\S#2#1#3}
\Crefformat{subsubsection}{\S#2#1#3}
\crefrangeformat{subsubsection}{\S#3#1#4 to~\S#5#2#6}
\Crefrangeformat{subsubsection}{\S#3#1#4 to~\S#5#2#6}
\crefmultiformat{subsubsection}{\S#2#1#3}{ and~\S#2#1#3}{, \S#2#1#3}{, and~\S#2#1#3}
\Crefmultiformat{subsubsection}{\S#2#1#3}{ and~\S#2#1#3}{, \S#2#1#3}{, and~\S#2#1#3}
\crefformat{appendix}{\S#2#1#3}
\Crefformat{appendix}{\S#2#1#3}
\crefrangeformat{appendix}{\S#3#1#4 to~\S#5#2#6}
\Crefrangeformat{appendix}{\S#3#1#4 to~\S#5#2#6}
\crefmultiformat{appendix}{\S#2#1#3}{ and~\S#2#1#3}{, \S#2#1#3}{, and~\S#2#1#3}
\Crefmultiformat{appendix}{\S#2#1#3}{ and~\S#2#1#3}{, \S#2#1#3}{, and~\S#2#1#3}
\crefformat{subappendix}{\S#2#1#3}
\Crefformat{subappendix}{\S#2#1#3}
\crefrangeformat{subappendix}{\S#3#1#4 to~\S#5#2#6}
\Crefrangeformat{subappendix}{\S#3#1#4 to~\S#5#2#6}
\crefmultiformat{subappendix}{\S#2#1#3}{ and~\S#2#1#3}{, \S#2#1#3}{, and~\S#2#1#3}
\Crefmultiformat{subappendix}{\S#2#1#3}{ and~\S#2#1#3}{, \S#2#1#3}{, and~\S#2#1#3}
\crefformat{subsubappendix}{\S#2#1#3}
\Crefformat{subsubappendix}{\S#2#1#3}
\crefrangeformat{subsubappendix}{\S#3#1#4 to~\S#5#2#6}
\Crefrangeformat{subsubappendix}{\S#3#1#4 to~\S#5#2#6}
\crefmultiformat{subsubappendix}{\S#2#1#3}{ and~\S#2#1#3}{, \S#2#1#3}{, and~\S#2#1#3}
\Crefmultiformat{subsubappendix}{\S#2#1#3}{ and~\S#2#1#3}{, \S#2#1#3}{, and~\S#2#1#3}

\graphicspath{{figures/}}

\title{The Effect of Data Ordering on Encoder Pre-Training}

\author{Yinghao Li \quad Ganyu Teng \quad Wei Ding \\
  Amazon Web Services \\
  \texttt{\{yinghli, tenganyu, dingwe\}@amazon.com}}

\begin{document}

\maketitle

\begin{abstract}
A fixed pre-training corpus can be shuffled across domains or presented one domain at a time.
We study how this choice affects what an encoder retains from each domain and its downstream performance.
We train encoders with the ModernBERT architecture at three sizes for one epoch over one multi-domain corpus, varying only the chunk order, at a constant learning rate after warmup.
At all three sizes, blocked runs forget the earlier domains, whereas shuffled runs end near their lowest held-out loss on every domain.
Chunk order changes the final loss far more than domain rebalancing does.
Downstream, ending on code lowers scores on several general-language tasks, with fine-tuning and a frozen encoder.
Ending on a task's own source domain brings small gains on some tasks.
We then extend code-ending runs with two short equal-length tails, one of more code and one of shuffled data.
The shuffled tail removes most of the rise in held-out loss and brings mean scores on the affected tasks close to or above the shuffle baseline, whereas the code tail does not.
These results suggest that briefly revisiting a mix of domains at the end of training limits the cost of blocked pre-training.
\end{abstract}

\section{Introduction}
\label{sec:intro}

\begin{figure*}[tp]
\centering
\includegraphics[width=\textwidth]{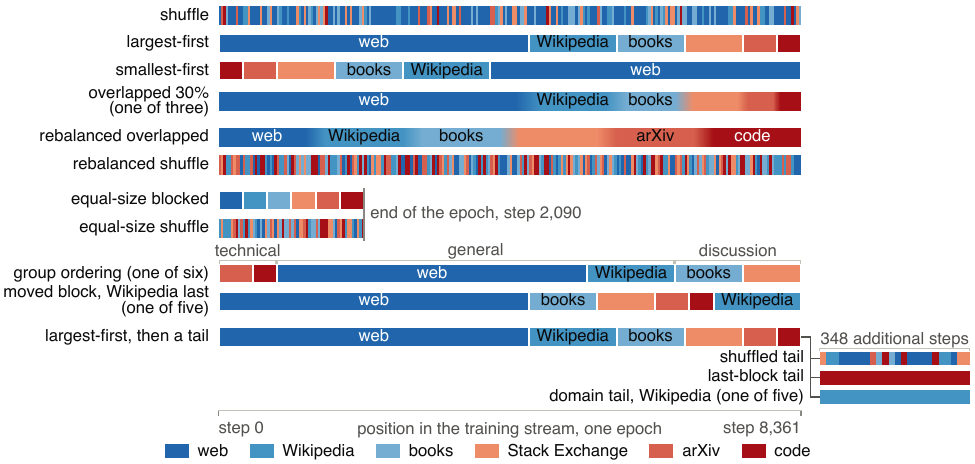}
\caption{Illustration of the ordering families.}
\label{fig:design}
\end{figure*}

Pre-training data is normally presented as one shuffled stream, yet work on curricula, changing data mixtures, end-of-training data and continual pre-training suggests that when data arrives matters as well as which data arrives~\citep{Bengio_2009_Curriculum, Albalak_2023_Online, Blakeney_2024_Upsampling, Ibrahim_2024_Continual}.
Even so, curricula have given little or no gain in small-scale pre-training~\citep{Campos_2021_Curriculum, Warstadt_2023_BabyLM}.
Continued pre-training makes decoders forget earlier data, both after a move to a new dataset~\citep{Ibrahim_2024_Continual} and across a sequence of domains~\citep{Yildiz_2024_Continual}.
For encoders the evidence is mixed.
Training RoBERTa~\citep{Liu_2019_RoBERTa} on four research domains in turn lowers its downstream scores on the earliest domain as the later ones are trained~\citep{Jin_2022_Lifelong}, whereas its perplexity on earlier domains shows little forgetting~\citep{Yildiz_2024_Continual}.
\citet{Yildiz_2024_Continual} compute that perplexity left to right and note that it is not well defined for a masked model.

We ask whether changing only the order of a fixed corpus alters what an encoder retains from each domain after one epoch, and whether these differences carry over to downstream tasks.
For the first question we track each domain's held-out loss, and for the second each task's score.
The loss cannot stand in for the scores, because models with the same pre-training loss can still differ on downstream tasks~\citep{Liu_2023_SameLoss}.
Each task is reported separately, since an average can hide differences in how tasks respond to the same ordering.

We pre-train our encoders from scratch, unlike the RoBERTa studies above.
Every ordering of a corpus is a permutation of the same fixed-length chunks of six domains, so two orderings of one corpus differ only in chunk order (\cref{fig:design}).
A rebalanced corpus with equal domain shares lets us separate the effect of rebalancing from the effect of order.
We measure the effect of rebalancing between the shuffles of the two corpora and the effect of order between a blocked ordering of the rebalanced corpus and its shuffle.
To isolate the data trained last, we continue finished checkpoints of a blocked run that ends on code.
We continue each checkpoint twice for the same number of steps, once on more code, the last-block tail, and once on data shuffled across domains, the shuffled tail.
The learning rate is held constant after warmup, so that a late block is not trained at a vanishing step size.
\citet{Luo_2025_LR_Decay} identify such a vanishing step size as a critical factor limiting the gains of quality-ordered curricula in large-language-model pre-training.
The encoders use the ModernBERT architecture~\citep{Warner_2024_ModernBERT}.
We train them at three sizes because larger language models forget less of their earlier training data~\citep{Tirumala_2022_Memorization, Yildiz_2024_Continual}.
Larger pre-trained models also forget less across a sequence of tasks~\citep{Ramasesh_2022_Scale}.
Such encoders can also serve as the backbone of Jev-style decision models~\citep{Almeida_2026_Jev}, which assign probabilities to predefined choices in tasks such as classification and routing.
Downstream evaluation covers ten tasks from different domains under full fine-tuning, and six of them also with a frozen encoder.
The findings include:
\begin{itemize}[leftmargin=*]
  \item \textbf{Blocked training leads to forgetting on earlier domains.} Each domain's loss rises after its block ends, whereas under shuffle every domain ends near its lowest loss.
    Each domain reaches a lower minimum loss when its block comes later.
    The order of the chunks changes the final held-out loss far more than rebalancing the corpus does.
    Forgetting and the effect of block position appear at all three model sizes.
  \item \textbf{Some tasks are sensitive to the ending domain.} A code ending lowers the scores of an acceptability task, a sentiment task and an inference task, and it lowers them more with a frozen encoder.
    In contrast, a code ending changes the score of a semantic-similarity task in the opposite direction.
    The change in a task's score with the ending domain agrees with how that score varies with each domain's held-out loss across orderings, most strongly for the acceptability task.
  \item \textbf{A short shuffled tail reduces forgetting and improves scores on the affected tasks.} The shuffled tail removes most of the rise in held-out loss and gives higher fine-tuned and frozen scores on the affected tasks than a last-block tail of the same length.
    The last-block tail adds to the rise and leaves the downstream gap in place.
\end{itemize}

\section{Related Work}
\label{sec:related}

\begin{figure*}[tp]
\centering
\includegraphics[width=\textwidth]{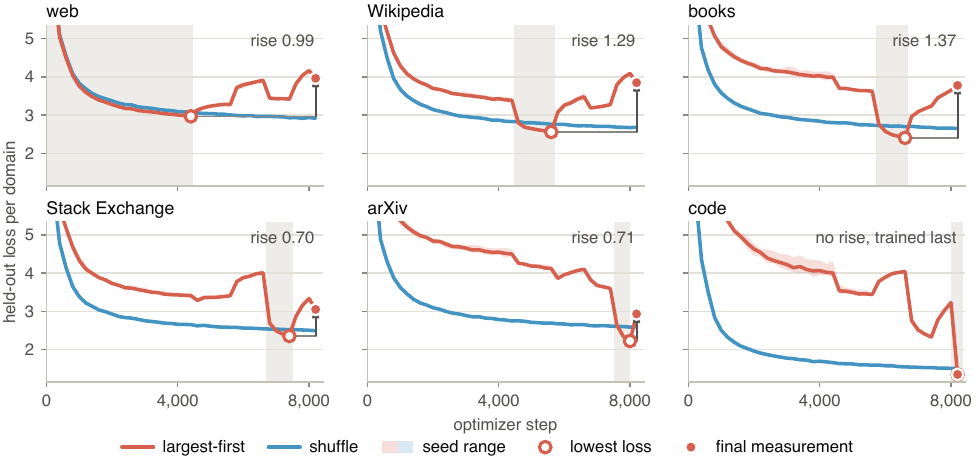}
\caption{Held-out loss of each domain under largest-first and shuffle. Gray marks each domain's block.}
\label{fig:forgetting_curves}
\end{figure*}

The proportions of domains in a pre-training corpus affect both held-out loss and downstream performance~\citep{Xie_2023_DoReMi}.
Curricula order examples by difficulty~\citep{Bengio_2009_Curriculum}.
In language-model pre-training, they speed up convergence in early and middle training and give lasting gains when used as a warmup before random sampling~\citep{Zhang_2025_Curriculum}.
The order of domains can matter even when their proportions are fixed.
\citet{Feng_2024_TwoPhase} found that two-phase pre-training of a decoder outperformed a random ordering of the same overall data mixture.
Upsampling selected domains near the end of training can improve performance on the benchmarks those domains target~\citep{Blakeney_2024_Upsampling}.
MiniCPM~\citep{Hu_2024_MiniCPM}, Llama~3~\citep{Grattafiori_2024_Llama3} and OLMo~2~\citep{OLMo_2025_OLMo2} are recent recipes that also end pre-training on a high-quality mixture while the learning rate decays.

Training on new tasks degrades what a network learned on earlier ones~\citep{McCloskey_1989_Interference}.
In continual pre-training, the order in which domains arrive also matters~\citep{Yildiz_2024_Continual}.
Studies of this setting give different accounts of what encoders retain.
\citet{Jin_2022_Lifelong} observed that as RoBERTa trained on four research domains in turn, downstream scores fell on both tasks of the earliest domain.
In contrast, \citet{Yildiz_2024_Continual} found little forgetting in a left-to-right perplexity of RoBERTa on earlier domains.
Within a single pre-training run, examples seen early are also forgotten as training continues~\citep{Jagielski_2023_Forgetting}.

Further pre-training on a target domain raises the scores on the tasks of that domain~\citep{Gururangan_2020_DAPT}.
Replaying earlier data during continual pre-training reduces forgetting~\citep{Ibrahim_2024_Continual}.
For blocked pre-training, these results raise two narrower questions about the ending block, whether ending on a domain's existing data helps its tasks, and whether a short shuffled tail reduces forgetting and restores downstream scores.

\section{Experimental Design}
\label{sec:design}

\begin{figure*}[tp]
\centering
\begin{subfigure}[t]{0.46\textwidth}
\centering
\includegraphics[width=\textwidth]{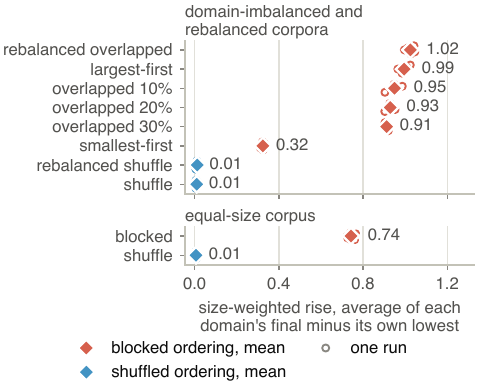}
\caption{Size-weighted rise.}
\label{fig:rise_by_ordering}
\end{subfigure}
\hfill
\begin{subfigure}[t]{0.46\textwidth}
\centering
\includegraphics[width=\textwidth]{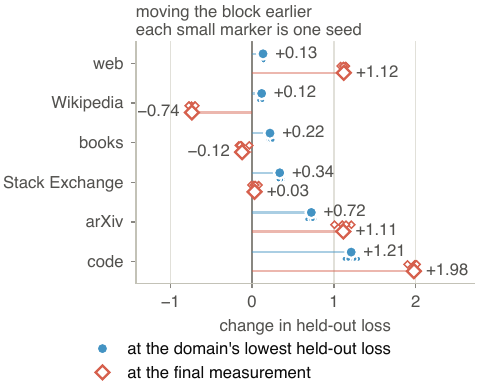}
\caption{Position effect.}
\label{fig:position_effect}
\end{subfigure}
\caption{Forgetting and block position at 19M. The position effect compares each domain's two block positions in largest-first and smallest-first.}
\label{fig:forgetting_panels}
\end{figure*}

\subsection{Corpus and Training}
\label{sec:design-corpus}

The pre-training corpus has six single-domain sources, which are web text from C4~\citep{Raffel_2020_T5}, Wikipedia~\citep{Wikimedia_2023_Dumps}, books from Project Gutenberg~\citep{Gutenberg_Project}, Stack Exchange posts~\citep{StackExchange_2023_Dump}, arXiv abstracts~\citep{Clement_2019_ArXiv}, and functions from CodeSearchNet~\citep{Husain_2019_CodeSearchNet}.
Packed into chunks of 1,024 tokens, they give about 2.1M training chunks and 2.2B training tokens.
We keep a held-out split of about 22K chunks disjoint from the training chunks.
The shares are uneven by design, from 53.3\% for web to 4.2\% for code, and we call the corpus with these uneven shares the domain-imbalanced corpus.
The rebalanced corpus keeps the same number of chunk positions and fills them with equal shares of the six domains, so it repeats chunks of the smaller domains and omits most of web.
The equal-size corpus trims every domain to the same size (\cref{app:corpus}).

We train encoders with the ModernBERT architecture~\citep{Warner_2024_ModernBERT} at 19M, 76M and 150M parameters (\cref{tab:models}) and hold the learning rate constant after a short warmup.
A run takes 8,361 steps of 256 chunks on the domain-imbalanced or rebalanced corpus and 2,090 steps for one epoch over the equal-size corpus.
Every run stops after its last complete batch (\cref{app:orderings}).

\subsection{Orderings}
\label{sec:design-orderings}

The baseline ordering, shuffle, is a seeded uniform permutation of every chunk.
Largest-first is six blocks in descending corpus share and ends on code, and smallest-first reverses that order and ends on web.
The overlapped orderings replace each boundary between the blocks of largest-first with a window over 10, 20 or 30\% of the smaller neighboring block, across which the sampling weights of the two domains change linearly.
These six orderings of the domain-imbalanced corpus are permutations of the same chunks, so they differ only in chunk order (\cref{fig:design}).

Two comparisons separate a change of order from a change of composition.
The shuffles of the domain-imbalanced and rebalanced corpora differ only in composition.
On the rebalanced corpus, the 20\% overlapped ordering differs from the shuffle only in order, and we call it the rebalanced overlapped ordering.
On the equal-size corpus, where no chunk repeats, we make the same comparison between a blocked ordering and a shuffle without the domain imbalance.
We vary the spacing between copies of a repeated chunk, with and without blocking, in two sets of four orderings.
These are four block-and-spacing orderings on the rebalanced corpus and four repeat-spacing orderings, in which every chunk of the equal-size corpus appears twice.

We vary the ending domain in two ways.
Five moved-block orderings move one domain's block to the end of largest-first, which also changes the order of the data before it.
Seven tails instead continue a finished largest-first run for 348 steps, 4.2\% of the schedule, on chunks of the same corpus.
The model trains on shuffled data in the shuffled tail, on the ending code block again in the last-block tail, and on one of the other five domains in each domain tail.
Because every tail starts from the same checkpoint and adds the same number of steps, two tails differ only in content.

The group orderings block the domains into three pairs and permute the pairs (\cref{app:orderings}).
When inference cost and latency limit the size of an encoder~\citep{Sun_2020_MobileBERT}, the order of its pre-training data remains one of the training choices left to vary.
We train every ordering above at 19M, so that all orderings can be compared across several pre-training seeds within our training budget.
At 76M and 150M we train only shuffle and six group orderings.
Three of the six reverse the two domains of their last group, so that the six end on six different domains (\cref{sec:scale}).

\subsection{Evaluation}
\label{sec:design-evaluation}

\begin{figure*}[tp]
\centering
\includegraphics[width=\textwidth]{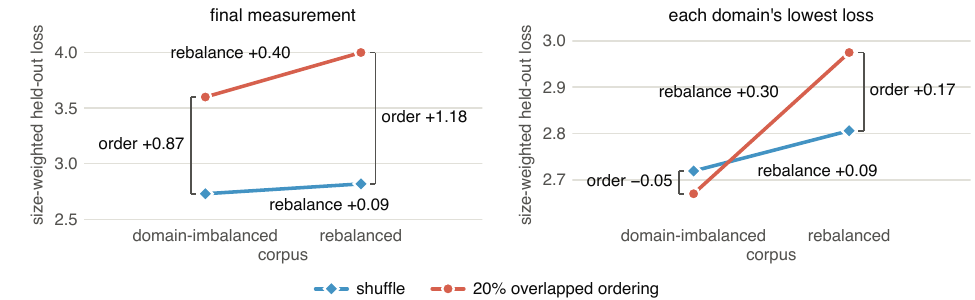}
\caption{Order and rebalance effects in size-weighted held-out loss at 19M.}
\label{fig:decomposition}
\end{figure*}

Held-out loss is the masked-language-model loss of each domain, measured during training on the same 128 held-out chunks per domain.
The size-weighted average over domains weights each domain by its share of the domain-imbalanced corpus for runs on that corpus and on the rebalanced corpus, and the equal-weighted average is a simple mean.
On the equal-size corpus, where every domain has the same share, the two averages coincide.
Because web holds over half of the size-weighted total, a difference between two orderings can have opposite signs under the two averages.
We therefore report both averages wherever they disagree.
Each domain's loss is taken at its lowest during training and at the final measurement, the last measurement of a run, which can come before its last step (\cref{app:evaluation}).
A domain's rise is its final held-out loss minus the lowest held-out loss measured for it during training.
An ordering's size-weighted rise is the size-weighted average of the six domains' rises, and its equal-weighted rise is their equal-weighted average.
The position effect is the change in a domain's loss when its block moves earlier or later.
We measure it at the domain's lowest loss and at the final measurement, as the loss at the earlier position minus the loss at the later one.

Downstream evaluation covers six GLUE tasks~\citep{Wang_2018_GLUE}, MNLI~\citep{Williams_2018_MNLI}, QQP~\citep{Iyer_2017_QQP}, SST-2~\citep{Socher_2013_SST}, QNLI~\citep{Rajpurkar_2016_SQuAD}, CoLA~\citep{Warstadt_2019_CoLA} and STS-B~\citep{Cer_2017_STSB}, each scored in its standard metric, and four domain-matched tasks whose text matches one pre-training domain.
These are arXiv topic classification~\citep{Hu_2020_OGB} and SciCite~\citep{Cohan_2019_SciCite} for arXiv, BoolQ~\citep{Clark_2019_BoolQ} for Wikipedia and defect detection~\citep{Zhou_2019_Devign, Lu_2021_CodeXGLUE} for code.
Each tests whether the block of its domain affects the task.
We call the five GLUE classification tasks the general-language tasks.
They are the six GLUE tasks other than the regression task STS-B.
In the fine-tuned evaluation, we train the whole encoder with a task head on each of the ten tasks.
In contrast, in the frozen evaluation we train only a task head on mean-pooled last-layer embeddings of the frozen encoder, for the six GLUE tasks (\cref{app:evaluation}).
Fine-tuned scores come from a search over three or four initial learning rates or from one fixed rate.

\section{Results}
\label{sec:results}

\subsection{Forgetting and Block Position}
\label{sec:forgetting}

\paragraph{Every Domain but the Last Forgets}
Under largest-first every domain reaches its lowest held-out loss inside its own block (\cref{fig:forgetting_curves} and \cref{app:results-loss}).
The five domains trained before code all finish above their own lowest held-out loss.
Under shuffle, in contrast, every domain ends at or near its lowest loss.
\Cref{fig:rise_by_ordering} summarizes each run by its size-weighted rise (\cref{sec:design-evaluation}), which is $0.99$ for largest-first against $0.01$ for shuffle.
On both the domain-imbalanced and the rebalanced corpus, every ordering that ends on code has a far larger size-weighted rise than shuffle.
The blocked ordering of the equal-size corpus also has a larger rise than its shuffle.
Smallest-first has the smallest size-weighted rise of the blocked orderings, because web, trained last, ends near its lowest loss and makes up over half of the size-weighted average.

\paragraph{Earlier Blocks Reach a Higher Loss}
Largest-first and smallest-first place each domain's block at two different positions in the schedule.
In every run, each of the six domains reaches the lower minimum held-out loss at its later position (\cref{fig:position_effect}).
A block that comes later starts from a model that has already trained on more data, so it reaches a lower minimum.
Over the six domains of largest-first, smallest-first and the three overlapped orderings, we regress each domain's lowest loss relative to shuffle on block position and on corpus share.
Block position is the fraction of the schedule at which the block is centered.
At a given corpus share, the fitted loss falls by $0.80$ from the start of the schedule to its end.
At the final measurement, four of the six domains also have the higher loss at the earlier position, but Wikipedia and books have the lower loss there.
In smallest-first web follows these two blocks, whereas in largest-first Stack Exchange, arXiv and code follow them.
Later blocks therefore also shape a domain's final loss.

\subsection{Order and Composition Effects}
\label{sec:order-reaches}

\begin{figure*}[tp]
\centering
\includegraphics[width=\textwidth]{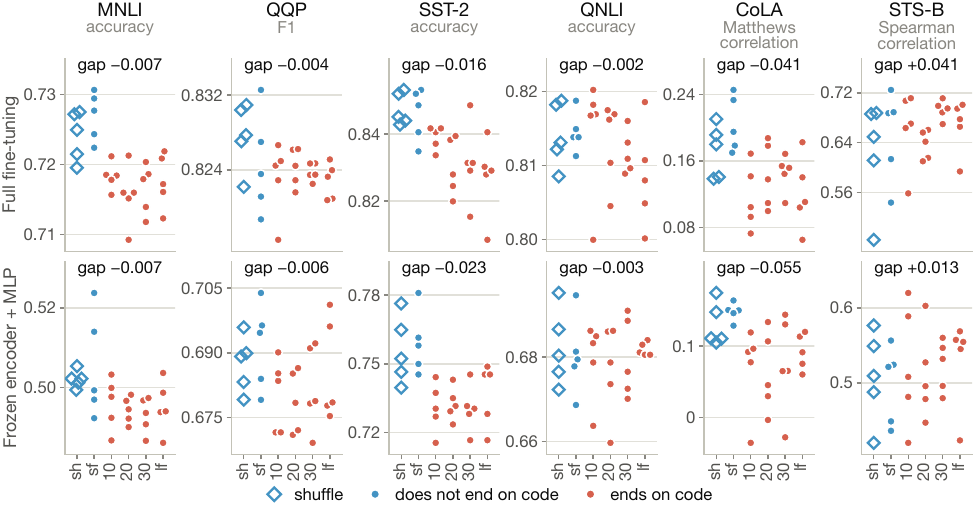}
\caption{Scores of every run of the six orderings at 19M, with fine-tuning under the three-rate search (\cref{app:evaluation}). Ticks abbreviate shuffle (sh), smallest-first (sf), the 10, 20 and 30\% overlapped orderings and largest-first (lf).}
\label{fig:division_strip}
\end{figure*}

Blocking the chunks raises the final held-out loss far more than rebalancing the corpus does (\cref{fig:decomposition} and \cref{app:results-loss}).
At the final measurement, the 20\% overlapped ordering ends $0.87$ above shuffle in size-weighted held-out loss on the domain-imbalanced corpus, and the rebalanced overlapped ordering ends $1.18$ above the rebalanced shuffle.
Rebalancing the corpus raises the same loss by $0.09$ under shuffle and by $0.40$ under the blocked order, so the two changes interact.
At each domain's lowest loss, the order effect on the rebalanced corpus is only $0.17$ size-weighted and $-0.04$ equal-weighted, which means that most of its final value is the rise of \cref{sec:forgetting}.
Under the shuffle, rebalancing lowers the equal-weighted final loss by $0.06$.
This is because the four smallest domains gain the most positions and the fall in their losses is larger than the rise in the losses of web and Wikipedia.

Because the rebalanced corpus repeats chunks, blocking it also brings copies of a repeated chunk closer together.
The rise could therefore come from repetition rather than from blocking.
To separate the two causes, we vary the spacing of the copies separately from blocking in two designs.
Blocking raises the size-weighted held-out loss at the final measurement by $1.19$ across the four block-and-spacing orderings of \cref{sec:design-orderings}.
It raises the same loss by $0.93$ across the four repeat-spacing orderings, in which every chunk of the equal-size corpus appears twice.
Neither design detects an effect of spacing or of its interaction with blocking.

\subsection{Downstream Effects of the Ending Block}
\label{sec:division}

\begin{figure*}[tp]
\centering
\includegraphics[width=\textwidth]{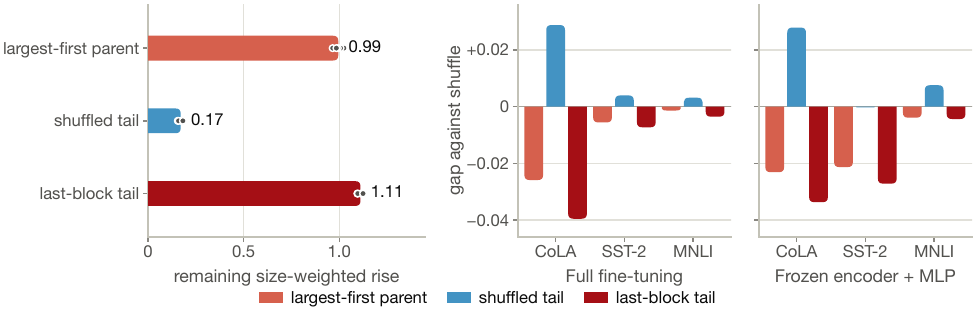}
\caption{The largest-first parent and its two tails, with fine-tuning under the four-rate search.}
\label{fig:decoupling}
\end{figure*}

Under both learning-rate searches, the four orderings that end on the code block score below shuffle on MNLI, SST-2 and CoLA (\cref{fig:division_strip} and \cref{app:results-downstream}).
These four are largest-first and the three overlapped orderings.
The code-ending gap on a task is the mean score of these four orderings minus the mean shuffle score.
On CoLA it is $-0.041$ Matthews correlation under the three-rate search and $-0.032$ under the four-rate search on the same runs.
The gaps on all three tasks are less negative under the four-rate search.
The variation between the six orderings is detected on SST-2 and CoLA under both searches and on MNLI under the three-rate search only.
We group the six orderings by whether they end on the code block, which places smallest-first with shuffle.
This code-ending grouping accounts for most of that variation.
On STS-B the code-ending gap is opposite in sign and is detected only when the four-rate runs are pooled.
Among the four domain-matched tasks, only arXiv topic classification has a detected code-ending gap, a gain of $+0.003$ accuracy under the code-ending orderings.

The same three gaps appear under the frozen evaluation (\cref{fig:division_strip}, bottom row).
On SST-2 and CoLA the frozen gaps are further from zero than the fine-tuned gaps.
One explanation is that fine-tuning makes up for part of what the ending block changed, because it updates every weight of the encoder.
With the frozen encoder and its MLP head, in contrast, the representation stays as pre-training left it.

\subsection{Shuffled and Last-Block Tails}
\label{sec:tail}
\label{sec:decoupling}

On average the shuffled tail removes $83\%$ of the largest-first parent's rise, whereas the last-block tail of the same length adds to it (\cref{fig:decoupling}, left panel, and \cref{app:results-loss,app:results-downstream}).

Under both evaluations the shuffled tail also gives higher mean scores than the last-block tail on MNLI, SST-2 and CoLA.
Even with its added steps, the last-block tail scores below shuffle on all three tasks, by as much as $0.040$ Matthews correlation on fine-tuned CoLA (\cref{fig:decoupling}).
The two tails thus rank in the same order in held-out loss and under both evaluations.

\subsection{Ending Domain--Tasks Alignment}
\label{sec:alignment}

Across the six orderings of \cref{sec:division}, a task may score higher when a particular domain's held-out loss is lower.
The task-domain dependence measures this association as the correlation between the task's mean score and the domain's mean final held-out loss across these orderings, with the sign flipped.
Because training a domain last lowers its final loss, the dependence predicts which endings should give a task a higher score than the other endings.
The domain tails and the moved-block orderings each put every domain last, and each treatment gives a gap matrix of scores minus the shuffle score.
Within-task alignment correlates a gap matrix with the dependence after centering each task's column in both, so that only the pattern across endings counts.

\begin{figure*}[!tp]
\centering
\includegraphics[width=\textwidth]{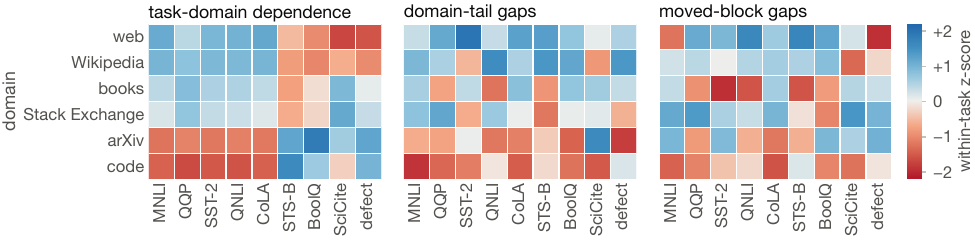}
\caption{The task-domain dependence and the fine-tuned gap matrices of both treatments at 19M.}
\label{fig:alignment_matrices}
\end{figure*}

CoLA scores are higher after a web, Wikipedia or books ending than after an arXiv or code ending (\cref{fig:alignment_matrices} and \cref{app:results-alignment}).
MNLI, QQP, SST-2 and QNLI follow this pattern less consistently.
In both gap matrices, this pattern repeats the main structure of the task-domain dependence.
Under fine-tuning the within-task alignment is $0.50$ for the domain tails and $0.43$ for the moved-block orderings, and both are detected.
CoLA contributes 87\% of the within-task covariance behind the moved-block alignment, and weighting the nine tasks equally still leaves an alignment of $0.34$ for the moved-block orderings.
Under the frozen evaluation the alignment is positive for both treatments, but it is detected only for the moved-block orderings.
The two fine-tuned gap matrices agree with each other, with a correlation of $0.87$ before any centering.

Training a domain last gives no detected gain on the tasks matched to it, with one exception.
Under either treatment SciCite, BoolQ and defect detection show no detected gain when their own domain is trained last.
The exception is the arXiv topic task, which gains $+0.003$ accuracy under both treatments and has no column in the dependence matrix.
To see how far plain text similarity reproduces the gap pattern, we also compare the gap matrices with two text measures.
The first measure is unigram similarity between each domain and each task's text, a token-frequency statistic of the kind used to select pre-training data~\citep{Xie_2023_DSIR}.
Its association with the gap matrices is somewhat weaker than that of the task-domain dependence.
An embedding similarity of the same texts shows no detected association with them.

\subsection{Results at 76M and 150M}
\label{sec:scale}

At 76M and 150M we train shuffle and six group orderings once each, with the same corpus and step count as at 19M.
The comparisons at these sizes therefore show direction only.
The six group orderings end on six different domains.
Every domain whose block is trained before the last ends above its lowest held-out loss, and under shuffle every domain ends near its lowest.
At every block position before the last, the median rise is smaller at 76M than at 19M and smaller at 150M than at 76M.
A pair of domains has a lower final held-out loss when it is trained later.
The fall of its final loss with group position has the same sign and a similar size at 76M, at 150M and in the six 19M group orderings, which end on only three domains.
Downstream, under fine-tuning at both sizes, the alignment between the group-ordering gaps and the 19M task-domain dependence stays positive but is not detected.
Most of this alignment comes from CoLA.
Both alignment values lie within the range of single runs of the 19M moved-block orderings, so the observations are consistent across sizes.

\subsection{Discussion and Practical Values}
\label{sec:discussion}

Studies of continued pre-training of RoBERTa report falling downstream scores on the earliest domain~\citep{Jin_2022_Lifelong} and little forgetting in a left-to-right perplexity~\citep{Yildiz_2024_Continual}.
Blocked pre-training from scratch shows the opposite pattern, a large rise in masked-language-model loss at every size we train and a drop of a few hundredths in the scores of a few tasks.
Ending on a domain also brings little consistent gain on the tasks matched to it.
In contrast, further pre-training on a target domain~\citep{Gururangan_2020_DAPT} and upsampling a domain near the end of training~\citep{Blakeney_2024_Upsampling} raise the scores on such tasks.
The tails and moved blocks here repeat or reorder data that the model trains on anyway, whereas those methods add target-domain data or raise its share.
The shuffled tail acts as a short replay of every domain at the end of training.
Replaying earlier data during continual pre-training also reduces forgetting~\citep{Ibrahim_2024_Continual}.
Interpolating between blocks does not replace such an ending, because the size-weighted rise of the 30\% overlapped ordering is almost as large as that of largest-first.
Several recent recipes also end on mixed data, a high-quality mixture on which they train while the learning rate decays~\citep{Hu_2024_MiniCPM, Grattafiori_2024_Llama3, OLMo_2025_OLMo2}.

When the target tasks are not yet known, a stream that must be blocked should end on shuffled data.
A shuffled tail equal to a few percent of the schedule removes most of the rise in held-out loss, whereas a last-block tail of the same length adds to it.
The encoder of a decision model such as Beveridge-Large-C, an open-weight model built on ModernBERT-large~\citep{Jothi_2026_Beveridge}, is one such case, because the decisions it will serve are not known when it is pre-trained.
When the target tasks are known, equal-length mixed and single-domain endings can be compared on them.
A model trained for general-language tasks may benefit from ending on web, Wikipedia or book text, because such endings raise the score on the acceptability task relative to an arXiv or code ending.
Their effect on the other general-language tasks is weaker and less consistent.
The same ordering changes frozen scores more than fine-tuned scores, so the choice should be judged on the target evaluation.
Finally, a report on a released encoder should state the data it was trained on last beside its corpus proportions, because the proportions alone omit part of what determined the downstream scores.

\section{Conclusion}
\label{sec:conclusion}

The ending block shapes what an encoder retains at the end of pre-training.
In one epoch over a blocked multi-domain corpus, every domain trained before the ending block ends above its own lowest held-out loss.
Blocking the chunks raises the final held-out loss far more than rebalancing the corpus does.
The ending domain changes downstream scores in a direction that differs from task to task and agrees with the task-domain dependence.
The agreement is clearest for an acceptability task.
On the affected tasks, whether a run ends on the code block accounts for most of the variation between the six orderings.
The forgetting and position effects also appear at 76M and 150M.
A shuffled tail equal to a few percent of the schedule removes most of the rise in held-out loss.
It also gives higher fine-tuned and frozen scores on the affected tasks than a last-block tail of the same length.
The last-block tail leaves those scores below the baseline.
A blocked stream should therefore end on shuffled data unless its target tasks are known.

\section*{Limitations}

Apart from the repeat-spacing orderings and the tails, every run trains for one epoch on corpora from the same six sources, mostly in blocked orderings under a learning rate that never decays.
A decaying schedule, a second epoch or a mixed stream could therefore shrink these effects.
In one epoch the ending domain and the chunk order before it change together, and the tails that isolate the ending add steps as well as content.
The encoders have at most 150M parameters.
Each ordering at 76M and 150M is trained once, so the comparisons at those sizes show direction only.
Most of the alignment comes from one acceptability task.
Unigram similarity shows a somewhat weaker association of the same kind, so the alignment does not separate an effect of shared vocabulary from a broader effect of the ending domain.
The downstream gaps are at most a few hundredths in each task's metric, largest on that acceptability task.

\bibliography{references}

\clearpage
\appendix
\setcounter{dbltopnumber}{4}

\section{Corpus and Training Details}
\label{app:corpus}

\Cref{tab:corpus} gives each domain's chunk count, corpus share, held-out count, rebalanced position count and equal-size count.

\begin{table*}[tp]
\centering
\small
\small
\begin{tabular}{lrrrrlr}
\toprule
Domain & Chunks & Share & Held-out & Rebalanced & Copies of & Equal-size \\
 &  & (\%) & chunks & positions & a chunk & chunks \\
\midrule
Web & 1,141,593 & 53.3 & 11,558 & 356,748 & 1 or 0 & 89,187 \\
Wiki & 321,073 & 15.0 & 3,256 & 356,748 & 2 or 1 & 89,187 \\
Books & 249,724 & 11.7 & 2,530 & 356,748 & 2 or 1 & 89,187 \\
StackEx & 214,049 & 10.0 & 2,172 & 356,748 & 2 or 1 & 89,187 \\
arXiv & 124,862 & 5.8 & 1,277 & 356,748 & 3 or 2 & 89,187 \\
Code & 89,187 & 4.2 & 912 & 356,748 & 4 & 89,187 \\
\midrule
Total & 2,140,488 & 100.0 & 21,705 & 2,140,488 &  & 535,122 \\
\bottomrule
\end{tabular}

\caption{The three corpora by domain. Wiki and StackEx stand for Wikipedia and Stack Exchange in every table.}
\label{tab:corpus}
\end{table*}

\paragraph{Source Collections}
Each domain comes from one public collection, so a chunk's domain is the collection it was built from.
We use no metadata field.
Web text is the English C4 corpus, \texttt{allenai/c4}~\citep{Raffel_2020_T5}, Wikipedia is the English dump \texttt{wikimedia/wikipedia}~\citep{Wikimedia_2023_Dumps}, and books is Project Gutenberg~\citep{Gutenberg_Project} as \texttt{manu/project\_gutenberg}.
Stack Exchange is \texttt{HuggingFaceGECLM/StackExchange\_Mar2023}, a copy of the Stack Exchange data dump~\citep{StackExchange_2023_Dump}, with the Stack Overflow and meta-discussion sites excluded, arXiv is the abstract field of \texttt{gfissore/arxiv-abstracts-2021}~\citep{Clement_2019_ArXiv}, and code is the whole-function field of CodeSearchNet, \texttt{code-search-net/code\_search\_net}~\citep{Husain_2019_CodeSearchNet}.
We record the revision of every collection, so a rebuild can load the same data.
Before tokenization, we drop documents shorter than fifty characters.

\paragraph{Chunk Packing}
We tokenize every retained document with the ModernBERT tokenizer and append its tokens to a running buffer, which we cut into chunks of 1,024 tokens.
A separator token marks each document boundary.
Only the final partial chunk of a domain is padded, so almost no training step spends capacity on padding.

\paragraph{Held-Out Split}
From each domain, 1\% of the chunks are held out under a fixed split seed before the training counts of \cref{tab:corpus} are taken, which gives 21,705 held-out chunks in total.
Held-out chunks are disjoint from training chunks by construction and are never re-split, so we measure every ordering at every size on the same chunks.

\paragraph{Domain-Imbalanced Corpus}
The domain shares of \cref{tab:corpus} are uneven by design, because on a corpus with equal shares the rebalanced corpus would be the same corpus and the rebalance effect would be zero.

\paragraph{Rebalanced Corpus}
The rebalanced corpus keeps the total of 2,140,488 positions and gives each domain one sixth of them, 356,748 positions.
A domain with more chunks than positions is subsampled, whereas a domain with fewer chunks repeats its shuffled chunks until the positions are full.
If $q$ is the integer part of the positions divided by the domain's chunk count and $r$ is the remainder, the first $r$ chunks of the shuffled domain appear $q + 1$ times and the others $q$ times.
Across the six domains, 1,355,643 distinct chunks are shown at least once.
The positions sum to the same total, so the number of repeated draws equals the number of web chunks never shown.
Because the total is fixed, the rebalanced shuffle trains for the same 8,361 steps as the shuffle of the domain-imbalanced corpus, so the two differ only in composition.

\paragraph{Equal-Size Corpus}
The equal-size corpus takes the leading 89,187 chunks of every domain's training split, as many as the smallest domain holds.
It holds 535,122 chunks, which take 2,090 optimizer steps.
The splits were shuffled when they were cut, so a leading slice is a random subsample of the domain.
No chunk is repeated, so this corpus removes the domain imbalance without the repetition that the rebalanced corpus needs.

\subsection{Training Details}
\label{sec:design-models}

\Cref{tab:models} gives every architecture, optimizer and schedule setting at the three sizes.
On the domain-imbalanced corpus the three models train for the same 8,361 steps of 256 chunks, so the 76M and 150M models are near the compute-optimal ratio of tokens to parameters~\citep{Hoffmann_2022_Chinchilla} and the 19M model trains on far more tokens per parameter.
Masking selects 30\% of the non-special tokens of each chunk for prediction and, as in BERT~\citep{Devlin_2019_BERT}, replaces 80\% of them with the mask token and 10\% with a random token and leaves the last 10\% unchanged.
The rate is above the 15\% of the original recipe and matches ModernBERT~\citep{Warner_2024_ModernBERT}.
The learning rate holds constant after warmup with no cooldown, so the ending block is trained at the full rate.

\begin{table*}[tp]
\centering
\small
\small
\begin{tabular}{lrrrl}
\toprule
Quantity & 19M & 76M & 150M & Note \\
\midrule
Parameters & 19,305,152 & 76,400,000 & 152,540,000 & 19M measured, the others analytic \\
Hidden size & 256 & 512 & 768 &  \\
Layers & 6 & 12 & 12 &  \\
Attention heads & 8 & 8 & 12 &  \\
Feed-forward width & 1,024 & 2,048 & 3,072 &  \\
Vocabulary & 50,368 & 50,368 & 50,368 & ModernBERT tokenizer \\
Sequence length & 1,024 & 1,024 & 1,024 & packed, one padded chunk per domain \\
Masking rate & 0.30 & 0.30 & 0.30 & BERT replacement rule \\
Optimizer & AdamW & AdamW & AdamW & $\beta$ 0.9 and 0.98, $\epsilon$ $10^{-6}$ \\
Weight decay & 0.01 & 0.01 & 0.01 & gradient clip 1.0 \\
Peak learning rate & $10^{-3}$ & $5{\times}10^{-4}$ & $3{\times}10^{-4}$ &  \\
Warmup steps & 167 & 167 & 167 & 0.02 of the schedule \\
Schedule & constant & constant & constant & constant after warmup \\
Chunks per step & 256 & 256 & 256 & device batch $\times$ accumulation \\
Tokens per step & 262,144 & 262,144 & 262,144 &  \\
Optimizer steps & 8,361 & 8,361 & 8,361 &  \\
Training-split tokens & 2,191,859,712 & 2,191,859,712 & 2,191,859,712 & last 72 chunks untrained \\
Tokens per parameter & 115.4 & 28.8 & 14.6 & against the nominal size \\
\bottomrule
\end{tabular}

\caption{Model and training settings at the three sizes.}
\label{tab:models}
\end{table*}

\section{Ordering Definitions}
\label{app:orderings}

An ordering is a list of pairs, a domain and a chunk index within that domain, one pair per training position.
We train on 256 positions per optimizer step and drop the last incomplete step, so an ordering of the 2,140,488 chunks of the domain-imbalanced corpus runs for 8,361 steps.
\Cref{tab:orderings} lists every ordering trained at 19M, with its definition, its corpus and its seed count, and \cref{tab:scaleup_orderings} lists the seven orderings trained at 76M and at 150M.
At 19M most orderings are trained at five seeds, the group orderings at three and the two equal-size orderings at twenty.
Shuffle, largest-first, smallest-first and the three overlapped orderings are trained at seven seeds.
Five of these seven seeds are evaluated under the three-rate search and all seven under the four-rate search (\cref{app:evaluation}).
Every ordering at 76M and 150M is trained once.

\paragraph{Position Allocation}
Every blocked and overlapped ordering starts from an allocation, one integer per domain summing to the number of positions.
Proportional allocation gives each domain a share of the positions equal to its share of the chunks, so on the domain-imbalanced corpus each domain fills as many positions as it has chunks and the ordering is a permutation of the corpus.
Equal allocation gives every domain the same number of positions, the 356,748 positions of the rebalanced corpus, so it resamples the chunks of every domain by design.

\paragraph{Shuffle, Blocked and Overlapped Orderings}
Shuffle is a uniform permutation of all chunks under the run's seed.
Largest-first concatenates six blocks in descending corpus share, in the order web, Wikipedia, books, Stack Exchange, arXiv and code, and ends on code.
Each block is a shuffle of that domain's own chunks.
Smallest-first concatenates the same six blocks in reverse and ends on web.
The three overlapped orderings keep the block order of largest-first and add a linear interpolation at each of the five interior boundaries.
The interpolation window spans 10, 20 or 30\% of the smaller of the two adjacent allocations, half on each side of the boundary.
Across the window the outgoing domain's weight falls linearly from one to zero while the incoming domain's weight rises from zero to one, so each position inside the window is a weighted draw between the two domains.
Using the smaller allocation keeps a large neighbor's window from covering most of a small domain.
As a result, the windows narrow toward the small end of the corpus.
A domain leaves the draw once it has filled its allocation, so its realized count equals its allocation exactly and the six orderings are permutations of the same chunks.

\paragraph{Orderings of the Rebalanced Corpus}
The rebalanced overlapped ordering is the 20\% overlapped ordering under equal allocation, so each domain fills its 356,748 positions from its own chunks at the multiplicities of \cref{app:corpus}.
The rebalanced shuffle permutes the same multiset of positions uniformly.
The two orderings differ only in order, and their difference is the order effect of \cref{sec:order-reaches}.

\paragraph{Orderings of the Equal-Size Corpus}
The equal-size blocked ordering keeps the block order of largest-first over the equal-size corpus of \cref{app:corpus}, and the equal-size shuffle permutes that corpus uniformly.
With this pair we repeat the blocked-against-shuffle comparison over 2,090 steps, without the domain imbalance.

\paragraph{Group Orderings}
The group orderings permute three groups of two domains, general (web and Wikipedia), discussion (books and Stack Exchange) and technical (arXiv and code).
Inside every group the larger domain trains first, so each group is two blocks.
The six permutations of the three groups give six orderings, and the first of them, general then discussion then technical, reproduces largest-first exactly.
Because the larger domain of every group trains first, the six reach only three ending domains, code, Stack Exchange and Wikipedia, each twice.
At 76M and 150M three of the six orderings reverse the two domains of their last group, so that web, books or arXiv trains last and the six orderings end on six distinct domains.
\Cref{tab:scaleup_orderings} gives the domain order and the ending domain of each.

\begin{table*}[tp]
\centering
\small
\setlength{\tabcolsep}{4pt}
\small
\begin{tabular}{>{\raggedright\arraybackslash}p{4.6cm}>{\raggedright\arraybackslash}p{7.6cm}>{\raggedright\arraybackslash}p{2.6cm}}
\toprule
Ordering & Domain order & Ending domain \\
\midrule
technical, discussion, general, reversed & arXiv, code, books, Stack Exchange, Wikipedia, web & web \\
discussion, technical, general & books, Stack Exchange, arXiv, code, web, Wikipedia & Wikipedia \\
technical, general, discussion, reversed & arXiv, code, web, Wikipedia, Stack Exchange, books & books \\
general, technical, discussion & web, Wikipedia, arXiv, code, books, Stack Exchange & Stack Exchange \\
discussion, general, technical, reversed & books, Stack Exchange, web, Wikipedia, code, arXiv & arXiv \\
general, discussion, technical & web, Wikipedia, books, Stack Exchange, arXiv, code & code \\
shuffle & every chunk permuted & mixed \\
\bottomrule
\end{tabular}

\caption{The seven orderings trained at 76M and 150M.}
\label{tab:scaleup_orderings}
\end{table*}

\paragraph{Moved-Block Orderings}
A moved-block ordering takes largest-first and moves one domain's block to the end, and the other five blocks stay in descending corpus share.
The five orderings move the web, Wikipedia, books, Stack Exchange and arXiv blocks, and largest-first itself serves as the code-ending member.
Each runs the full 8,361 steps at five seeds.

\paragraph{Tail Definitions}
A tail continues a finished largest-first run from its final checkpoint at step 8,361 for 348 further steps at the same constant rate.
We restore the optimizer state and add no fresh warmup.
Those steps consume 89,088 positions, 4.2\% of the schedule, and end at step 8,709.
Each tail seed continues the parent run of the same seed.
A tail consumes the leading positions of the ordering that supplies it.
The shuffled tail draws from a uniform permutation of the whole corpus, so it holds every domain in corpus proportion and no block structure.
The last-block tail draws from a blocked ordering that begins with code.
Because a tail is shorter than the code block, the last-block tail holds code alone.
Each of the five domain tails draws from a blocked ordering that begins with web, Wikipedia, books, Stack Exchange or arXiv, and by the same argument it holds that domain alone.
The last-block tail supplies the code ending of the domain-tail treatment.
Every tail draws its chunks from the corpus its parent trained on.

\paragraph{Block Structure and Repeat Spacing}
Equal allocation repeats chunks, so an ordering of the rebalanced corpus has two properties at once, whether the domains are blocked and how far apart the copies of a repeated chunk fall.
Two operators separate them.
Clustering moves every extra copy of a repeated chunk to the domain's positions immediately after its first appearance, the closest spacing the domain's positions allow.
Spreading places the copies at equal intervals over the domain's positions, the widest spacing available.
Both operators work within one domain and move only chunks with more than one copy, so every position keeps its domain, the multiset is unchanged and no random number is drawn.
The rebalanced overlapped ordering is itself the blocked member with spread repeats, because equal allocation fills a domain's positions by repeating its shuffled chunks.
Clustering it, clustering the rebalanced shuffle and spreading the rebalanced shuffle give the other three block-and-spacing orderings.
\Cref{app:statistics} gives the contrasts estimated from the four.

\paragraph{Repeat-Spacing Orderings}
With the repeat-spacing orderings we repeat the spacing comparison on a corpus where repetition is exact and equal.
Equal allocation over twice the equal-size total gives every domain 178,374 positions for its 89,187 chunks, so every chunk appears exactly twice and the ordering runs for 4,180 steps.
Four orderings cross block structure with spacing.
At the wide spacing the two copies of a chunk are a whole domain apart.
The blocked member reaches this spacing by repeating its shuffled chunks, and the shuffled member reaches it through the spreading operator.
At the narrow spacing both members place the two copies at least 512 positions apart.
No optimizer step of 256 positions can then hold both copies of one chunk, so under all four orderings each step holds 256 distinct chunks.

\paragraph{Order Check}
Before training, we build the trainer's own data loader for an ordering and compare the chunks it yields with the ordering's list of pairs, position by position, over the first 128 to 4,096 positions.
Every check passes, whereas the same check fails at every compared position when the loader is asked to shuffle the chunks.

\begin{table*}[tp]
\centering
\small
\setlength{\tabcolsep}{4pt}
\small
\begin{tabular}{@{}>{\raggedright\arraybackslash}p{0.31\textwidth}>{\raggedright\arraybackslash}p{0.34\textwidth}lr@{}}
\toprule
Ordering & Definition & Corpus & Seeds \\
\midrule
shuffle & a seeded uniform permutation & domain-imbalanced & 7 \\
largest-first & six blocks, web to code & domain-imbalanced & 7 \\
smallest-first & the same blocks reversed & domain-imbalanced & 7 \\
overlapped 10\%, 20\% and 30\% & a 10, 20 or 30\% interpolation between blocks & domain-imbalanced & 7 \\
rebalanced overlapped & a 20\% interpolation over equal positions & rebalanced & 5 \\
rebalanced shuffle & the same positions, shuffled & rebalanced & 5 \\
group ordering general, discussion, technical & web, Wikipedia, books, Stack Exchange, arXiv, code & domain-imbalanced & 3 \\
group ordering general, technical, discussion & web, Wikipedia, arXiv, code, books, Stack Exchange & domain-imbalanced & 3 \\
group ordering discussion, general, technical & books, Stack Exchange, web, Wikipedia, arXiv, code & domain-imbalanced & 3 \\
group ordering discussion, technical, general & books, Stack Exchange, arXiv, code, web, Wikipedia & domain-imbalanced & 3 \\
group ordering technical, general, discussion & arXiv, code, web, Wikipedia, books, Stack Exchange & domain-imbalanced & 3 \\
group ordering technical, discussion, general & arXiv, code, books, Stack Exchange, web, Wikipedia & domain-imbalanced & 3 \\
shuffled tail & shuffled chunks of the whole corpus & domain-imbalanced & 5 \\
last-block tail & a tail of its own last block & domain-imbalanced & 5 \\
equal-size blocked & the largest-first block order & equal-size & 20 \\
equal-size shuffle & a uniform permutation & equal-size & 20 \\
rebalanced overlapped, clustered repeats & repeats made consecutive & rebalanced & 5 \\
rebalanced shuffle, clustered repeats & repeats made consecutive & rebalanced & 5 \\
rebalanced shuffle, spread repeats & repeats spread evenly & rebalanced & 5 \\
equal-size blocked, spread repeats & blocked, repeats one domain length apart & equal-size, each chunk twice & 5 \\
equal-size blocked, spacing 512 & blocked, repeats 512 positions apart & equal-size, each chunk twice & 5 \\
equal-size shuffle, spread repeats & shuffled, repeats one domain length apart & equal-size, each chunk twice & 5 \\
equal-size shuffle, spacing 512 & shuffled, repeats 512 positions apart & equal-size, each chunk twice & 5 \\
moved-block, web, Wikipedia, books, Stack Exchange or arXiv last & the named block moved to the end & domain-imbalanced & 5 \\
web, Wikipedia, books, Stack Exchange and arXiv tails & a tail of the named domain alone & domain-imbalanced & 5 \\
\bottomrule
\end{tabular}

\caption{Every ordering trained at 19M. A row that names several orderings gives the seed count of each.}
\label{tab:orderings}
\end{table*}

\section{Evaluation Details}
\label{app:evaluation}

\paragraph{Tasks and Metrics}
The six tasks evaluated under both the fine-tuned and the frozen evaluation are MNLI~\citep{Williams_2018_MNLI}, QQP~\citep{Iyer_2017_QQP}, SST-2~\citep{Socher_2013_SST}, QNLI~\citep{Rajpurkar_2016_SQuAD}, CoLA~\citep{Warstadt_2019_CoLA} and STS-B~\citep{Cer_2017_STSB} from GLUE~\citep{Wang_2018_GLUE}.
Each is scored in its own metric, accuracy for MNLI, SST-2 and QNLI, F1 for QQP, the Matthews correlation for CoLA and the Spearman correlation for STS-B.
The four domain-matched tasks are topic classification of arXiv titles and abstracts into the 40 subject areas of ogbn-arxiv under its official time split~\citep{Hu_2020_OGB}, citation intent in SciCite~\citep{Cohan_2019_SciCite}, yes-or-no questions over a passage in BoolQ~\citep{Clark_2019_BoolQ}, and defect detection over C functions~\citep{Zhou_2019_Devign, Lu_2021_CodeXGLUE}.
SciCite is scored by macro F1 and the other three by accuracy.
Every score is reported on the validation split of its task, the matched validation split for MNLI.

\paragraph{Excluded Tasks}
We drop MRPC~\citep{Dolan_2005_MRPC} and RTE~\citep{Dagan_2006_RTE1, BarHaim_2006_RTE2, Giampiccolo_2007_RTE3, Bentivogli_2009_RTE5} because their scores do not exceed a constant predictor, so neither can show an effect.
A predictor that answers every MRPC pair positively reaches 0.8122 F1, above the 0.8067 the runs reach under the three-rate search.
On RTE, the majority label reaches 0.527 accuracy on a validation set of 277 examples, and the runs do not differ from it.
Two retained tasks also have a strong constant predictor, since the majority label reaches 0.622 on BoolQ and 0.2297 on the arXiv topic task.
The scores of \cref{tab:cross_domain} are above both.

\paragraph{Fine-Tuning Protocols}
We fine-tune every parameter of the encoder together with a fresh task head for three epochs at batch 32 from one fixed seed.
Runs of one ordering therefore differ in their pre-training seed and not in their fine-tuning seed.
The learning rate of every fine-tuning run decays linearly from its stated value to zero over the three epochs, without warmup, so each rate below is an initial rate.
We truncate and pad GLUE inputs to 128 tokens and domain-matched inputs to 512 tokens.
We fine-tune on the domain-matched tasks under the same protocol and rate as on the GLUE tasks.
Fine-tuning follows one of three protocols, two searches over the learning rate and one fixed rate.
\Cref{tab:lr_selection} gives the two searches.
Under the three-rate search, we fine-tune each run at $1.0 \times 10^{-5}$, $2.0 \times 10^{-5}$ and $3.0 \times 10^{-5}$ and keep the best on the task's own metric.
We use it at five seeds for the code-ending analysis of the six orderings, the domain-matched tasks and the task-domain dependence.
Under the four-rate search, we fine-tune each run at $2.0 \times 10^{-5}$, $3.0 \times 10^{-5}$, $5.0 \times 10^{-5}$ and $1.0 \times 10^{-4}$ and keep the best on the task's own metric.
We use it for the code-ending analysis on the same five seeds and at seven seeds.
With seven seeds for each of the six orderings, shuffle included, we also use it for the two tails of largest-first, the single-ordering comparisons and the correlation between the two evaluations.
Under the fixed rate, we fine-tune each checkpoint once per task, at $1.0 \times 10^{-4}$ at 19M and $5.0 \times 10^{-5}$ at 76M and 150M.
We use it for the domain tails, the moved-block orderings and the 76M and 150M runs.
We select a searched score on the split it is reported from.
Most selections fall at the largest rate of the grid (\cref{tab:lr_selection}), including every selection on QQP and STS-B under the four-rate search.
Because the protocols choose the rate differently, gaps are compared only within one protocol.

\begin{table*}[tp]
\centering
\small
\setlength{\tabcolsep}{4pt}
\small
\begin{tabular}{@{}>{\raggedright\arraybackslash}p{0.19\textwidth}>{\raggedright\arraybackslash}p{0.21\textwidth}r>{\raggedright\arraybackslash}p{0.33\textwidth}r@{}}
\toprule
Protocol & Grid & Selections & Counts & Share at \\
 &  &  &  & maximum \\
\midrule
three-rate search & $10^{-5}$, $2{\times}10^{-5}$, $3{\times}10^{-5}$ & 400 & 373 at $3{\times}10^{-5}$, 25 at $2{\times}10^{-5}$, 2 at $10^{-5}$ & 0.9325 \\
four-rate search & $2{\times}10^{-5}$, $3{\times}10^{-5}$, $5{\times}10^{-5}$, $10^{-4}$ & 1,010 & 888 at $10^{-4}$, 107 at $5{\times}10^{-5}$, 14 at $3{\times}10^{-5}$, 1 at $2{\times}10^{-5}$ & 0.8792 \\
four-rate search, six GLUE tasks & $2{\times}10^{-5}$, $3{\times}10^{-5}$, $5{\times}10^{-5}$, $10^{-4}$ & 750 & 695 at $10^{-4}$ & 0.9267 \\
\bottomrule
\end{tabular}

\caption{Learning-rate selections under the two searches. A selection is one task on one run.}
\label{tab:lr_selection}
\end{table*}

\paragraph{Frozen Evaluation}
For the frozen evaluation, we take the last layer's token states from the encoder in evaluation mode under no gradient and average them over non-padding positions.
Each input is truncated and padded to 128 tokens, and the two texts of a pair task are encoded together, as in fine-tuning.
We then train a head on those vectors alone.
The head has one hidden layer of 256 units with dropout 0.1 and a linear output.
It trains at rate $1.0 \times 10^{-3}$ and batch 256 for at most twenty epochs from one fixed seed, and it stops early after five epochs without improvement in loss on the validation split its score is reported on.
Nothing in the encoder changes, so the head cannot repair a representation.
A frozen score therefore measures the representation as pre-training produced it.
The head is small and nonlinear, so a frozen score is not a measure of linear separability.

\paragraph{Held-Out Loss Measurement}
Held-out loss is the cross-entropy of the masked predictions per domain, with the natural logarithm, averaged over masked tokens.
During training we measure it on the leading 128 chunks of each domain's held-out split in stored order, the same chunks at every measurement and under every ordering.
We mask 30\% of the non-special tokens of each chunk, rounded down, so a measurement makes at most 39,296 masked predictions per domain.
The window covers from 1.1\% of web's held-out split to 14.0\% of code's.
Held-out loss is measured every 200 steps for shuffle, largest-first, smallest-first, the three overlapped orderings and every ordering of the rebalanced corpus.
The equal-size and repeat-spacing orderings are measured every 50 steps, and the group orderings, the tails, the moved-block orderings and the 76M and 150M runs every 20 steps.
Under the other two schedules we also measure at the last step of the run, whereas under the 200-step schedule the last measurement is step 8,200, 161 steps before the epoch ends.
The final measurement of a run is the last measurement of its schedule.
Measuring the whole 21,705-chunk split on one checkpoint per ordering gives a higher size-weighted loss than the 128-chunk measurement in all 23 orderings.
The difference is 0.0280 on average, with a median of 0.0279, a standard deviation of 0.0080 and a range of $+0.0156$ to $+0.0403$.

\section{Statistical Methods}
\label{app:statistics}

\subsection{Tests and Corrections}
\label{sec:design-statistics}

Two kinds of test support every comparison between groups of runs.
The first is Welch's unequal-variance $t$ test~\citep{Welch_1947_Test}, two-sided on run-level values.
It comes with a bootstrap interval on the raw difference over 10,000 resamples and with Hedges $g$ for the standardized size.
The second is an exact permutation test, which relabels the runs of the two groups.
Its two-sided $p$ is the share of relabelings whose difference of means is at least as large in magnitude as the observed one.
Where a direction is predicted, we use its one-sided $p$, which counts only the relabelings with a difference at least as large in that direction.
Where the runs of the two groups pair by a shared parent, as the two tails do, the exact sign-flip test instead flips the sign of each pair's difference over all $2^n$ assignments of $n$ pairs.
We quote a Welch $p$ only beside the exact $p$ of the same comparison.
Where a table gives Welch values alone, as \cref{tab:decomposition} does, \cref{app:results-loss} states the exact $p$ of every row.
The exact value determines the conclusion where the two disagree, and an interval that excludes zero is not taken as significance where the exact test disagrees.
In the main text, we call an effect detected when its p-value falls below the significance level set here, 0.05 for a single comparison and 0.025 for each alignment test.

The observed labeling is itself one of the relabelings, so an exact $p$ is never below one over their number.
We call the lowest value a design can reach its smallest attainable $p$.
With two groups of equal size the mirror of the observed labeling is also counted, so the two-sided smallest attainable $p$ is twice that value.
The ending-group contrast at the two larger sizes chooses two of six orderings, which gives $15$ relabelings and a smallest attainable $p$ of $1/15 = 0.0667$.
No result on that design can therefore reach $0.05$.
A $p$ is an exact enumeration wherever the reference set holds at most $200{,}000$ relabelings and a sampled estimate over $200{,}000$ draws above that size.
Three designs fall above that size.
The order effect on the equal-size corpus compares twenty runs against twenty over $137{,}846{,}528{,}820$ relabelings, and the second arXiv topic test compares twenty against ten over $30{,}045{,}015$.
The code-ending test at seven seeds compares twenty-eight runs against seven over $6{,}724{,}520$ relabelings.

We apply Holm's step-down correction~\citep{Holm_1979_Sequential} within each family that the design specifies and never across families.
The seven single-ordering contrasts against the shuffle within a domain-matched task form one family per task.
Within each treatment, the fine-tuned and frozen alignment tests form a two-member family under a Bonferroni correction, so each alignment test is run at an alpha of $0.025$.
We do not correct the thirty single-ordering comparisons of the five non-shuffle orderings against the shuffle on the six tasks (\cref{app:results-downstream}).
The two below $0.05$ are therefore each detected on their own and do not identify a best ordering.
Every other $p$ in this paper is uncorrected, except the Holm-corrected values for the code-ending gaps across the six GLUE tasks, which \cref{app:results-downstream} gives as a check.
We report a comparison above its level as no detected effect at its seed count.
A detection in this paper therefore rests on an uncorrected p-value below its stated level.
Across the many tests reported, a few detections are expected by chance.

\subsection{Variation, Grouping and Residual Tests}

Three tests apply to the six orderings of \cref{sec:division} on one task.
The one-way $F$ test asks whether the six orderings differ at all, on $5$ and $24$ degrees of freedom for six orderings at five runs each.
The test of the code-ending gap is the exact permutation test above, with the four code-ending orderings as the treatment group and the shuffle as the baseline, twenty runs against five over $53{,}130$ relabelings.
The code-ending grouping puts shuffle and smallest-first in one group and the four code-ending orderings in the other (\cref{sec:division}).
With $\bar{y}_k$ the mean score of ordering $k$ over its $n_k$ runs, $\bar{y}_G$ the mean over the $n_G$ runs of group $G$ and $\bar{y}$ the mean over all runs, the share of the variation the grouping accounts for is $\sum_{G} n_G (\bar{y}_G - \bar{y})^2$ over the two groups divided by the between-ordering sum of squares $\sum_{k} n_k (\bar{y}_k - \bar{y})^2$.
The residual test repeats the $F$ test on the between-ordering sum of squares that remains once the grouping's part is removed, on $4$ and $24$ degrees of freedom.
At seven runs per ordering, the one-way $F$ test has $5$ and $36$ degrees of freedom and the residual test $4$ and $36$.
The code-ending test then compares twenty-eight runs against seven.
The arXiv topic task has a second test of the code-ending gap with smallest-first added to the baseline, twenty runs against ten over $30{,}045{,}015$ relabelings.

\subsection{Loss Decomposition}

The decomposition divides one held-out loss difference into two effects, using three orderings, the rebalanced overlapped ordering, the rebalanced shuffle and the shuffle of the domain-imbalanced corpus.
The total is the rebalanced overlapped ordering minus the domain-imbalanced shuffle.
Of the two effects, the rebalance effect is the rebalanced shuffle minus the domain-imbalanced shuffle, two uniform shuffles that differ only in composition.
Similarly, the order effect is the rebalanced overlapped ordering minus the rebalanced shuffle, two permutations of the same positions that differ only in chunk order.
By construction, the total equals the sum of the two effects.
The 20\% overlapped ordering of the domain-imbalanced corpus completes a two-by-two design of corpus by chunk order.
Its difference from the shuffle is the order effect on the domain-imbalanced corpus, and the rebalanced overlapped ordering minus it is the rebalance effect under the blocked order.
The interaction is the order effect on the rebalanced corpus minus the order effect on the domain-imbalanced corpus, which equals the rebalance effect under the blocked order minus the rebalance effect under the shuffle.
Two choices set the size of each effect, and we report both.
The measurement point is either each domain's lowest loss during training or the final measurement at step 8,200 (\cref{app:evaluation}).
The average over the six domains is either size-weighted, with the shares of the domain-imbalanced corpus for every ordering, or equal-weighted (\cref{sec:design-evaluation}).

\subsection{Block, Spacing and Interaction Contrasts}

Four orderings on the rebalanced corpus, at five runs each, cross two factors, block structure and the spacing of repeated chunks.
For block structure, the blocked level is the rebalanced overlapped ordering and the shuffled level is the rebalanced shuffle.
For spacing, the spread level spaces every repeat evenly and the clustered level makes every repeat consecutive.
We write the four orderings as blocked-spread, shuffled-spread, blocked-clustered and shuffled-clustered.
The block contrast is $\tfrac{1}{2}[(\text{blocked-spread} - \text{shuffled-spread}) + (\text{blocked-clustered} - \text{shuffled-clustered})]$, the spacing contrast is $\tfrac{1}{2}[(\text{blocked-spread} - \text{blocked-clustered}) + (\text{shuffled-spread} - \text{shuffled-clustered})]$, and the interaction is the difference between the two inner differences of the block contrast.
In coefficients over the four orderings in that order, the three are $(\tfrac{1}{2}, -\tfrac{1}{2}, \tfrac{1}{2}, -\tfrac{1}{2})$, $(\tfrac{1}{2}, \tfrac{1}{2}, -\tfrac{1}{2}, -\tfrac{1}{2})$ and $(1, -1, -1, 1)$, which are mutually orthogonal, so each contrast is estimated free of the others.

Each contrast compares ten runs against ten, so its exact reference set holds $184{,}756$ relabelings and its smallest attainable $p$ is $1.08\times 10^{-5}$.
Two limits apply to this design.
The spacing and interaction tests relabel runs across the two block levels, so a block effect of about one in size-weighted held-out loss leaves them almost no power (\cref{app:results-loss}).
The two clustered orderings present fewer distinct chunks per optimizer step than the two spread orderings, because consecutive copies of a chunk fall in one step.
The spacing contrast is therefore confounded with gradient diversity, and we attribute it to neither cause (\cref{app:results-loss}).
The repeat-spacing design places the two copies of every chunk of the equal-size corpus at least $512$ positions apart (\cref{app:orderings}).
Every ordering then presents $256$ distinct chunks per step, which removes the confound.

\subsection{Position Regressions}
\label{app:position-regressions}
The position regression uses the five blocked orderings of the domain-imbalanced corpus, largest-first, smallest-first and the three overlapped orderings.
We regress each domain's lowest loss relative to the shuffle's on block position and on corpus share together.
The fit covers the 30 cells of five orderings by six domains.
Block position is the fraction of the schedule at which a block is centered, taken from the ordering as trained so that overlap between blocks counts.
Four of the five orderings share the block order of largest-first, so the 30 cells are not independent.
The p-values of the fit nevertheless treat them as if they were.
A second fit centers each ordering on its own mean, so only differences between domains within an ordering enter.

The response of the group-position model is a group's final held-out loss, equal-weighted over its two domains.
We fit the model at each size over the 18 group-by-ordering cells of the six group orderings.
Its predictors are six ordering indicators without an intercept, two group indicators, one numeric group-position predictor taking 0, 1 or 2, and two indicators for the group that follows, with general as the reference.
The model therefore has eleven coefficients and seven residual degrees of freedom.
The model has no separate term for the group that ends the run, so the slope on group position includes that group's lower final loss.

\subsection{Task-Domain Dependence}

The task-domain dependence is a matrix with one row per domain and one column per task, built from the six orderings of \cref{sec:division}, which are permutations of the same chunks and are scored under the three-rate search (\cref{app:evaluation}).
For each task, each ordering's score is averaged over that ordering's five seeds and each domain's final held-out loss is averaged over the same seeds.
That gives one score vector and six loss vectors of length six, and the entry for a task and a domain is the Pearson correlation between the score vector and that domain's loss vector with the sign flipped.
The matrix has a column for each of the six GLUE tasks and for SciCite, BoolQ and defect detection.
The arXiv topic task has no column, so it enters no alignment test and we report its gaps beside the others descriptively.
Every domain's loss vector varies across the six orderings, so the fine-tuned test runs over nine tasks and 54 cells and the frozen test over the six GLUE tasks and 36 cells.

Across the six orderings the final losses of the two domains in each group of \cref{app:orderings} correlate closely, at 0.948 for web and Wikipedia, 0.986 for books and Stack Exchange and 0.964 for arXiv and code.

\subsection{Alignment and Its Null Distribution}

Alignment is the Pearson correlation between a gap matrix and the task-domain dependence over all cells.
Its null distribution comes from the $720$ relabelings of the six ending domains, each of which permutes the rows of the task-domain dependence and leaves the gap matrix unchanged.
The smallest attainable one-sided $p$ is therefore $1/720 = 0.00139$.
Write the task-domain dependence $T$ and the gap matrix $G$ over $m$ ending domains and $k$ tasks, with $n = mk$ cells, and decompose each into a grand mean, a task main effect and a within-task residual,
\begin{equation}
T_{dt} = \bar{T} + a_t + u_{dt}, \qquad G_{dt} = \bar{G} + b_t + v_{dt},
\label{eq:align-split}
\end{equation}
where $\sum_d u_{dt} = \sum_d v_{dt} = 0$ for every task $t$.
The cross terms between a main effect and a residual vanish under the constraints of \cref{eq:align-split}, so the Pearson correlation over all cells is
\begin{equation}
r = \frac{m\sum_t a_t b_t + \sum_{d,t} u_{dt} v_{dt}}{n\, s_T\, s_G}.
\label{eq:align-two-parts}
\end{equation}

A relabeling permutes the rows of $T$, so it leaves unchanged every $a_t$, the first term of \cref{eq:align-two-parts}, $s_T$ and $s_G$.
Averaged over all relabelings, the second term is zero, because every column of $u$ sums to zero.
The mean of the null distribution is therefore the first term on the correlation scale, and we call the observed $r$ minus that mean the tested component.
The within-task correlation, the Pearson correlation of $u$ against $v$ over the same cells, is $\sum_{d,t} u_{dt} v_{dt}$ divided by $n\, s_u s_v$.
Both denominators are unchanged by a relabeling, so the raw statistic is a strictly increasing function of the within-task statistic under the null.
The two statistics therefore have the same exact $p$.

The first term compares each task's average measured change with its average predicted change.
A treatment that shifts whole task columns therefore moves the center of the null away from zero.
The tested component and the within-task form remove this shift.
The within-task statistic centers each task column without scaling it, so a task enters weighted by the variation of its own gaps in its own metric.
As a result, one task measured by Matthews correlation can outweigh several measured by accuracy.
The column-standardized form divides each column of both matrices by its own standard deviation before correlating, which gives every task the same weight.
This form equals the plain mean of the per-task correlations between the six gaps and the six dependence values.

\subsection{Text Comparators}

Because the task-domain dependence is built from behavior, we add two measures of text similarity as comparators.
Each is computed for every task and domain and correlated with the same cells of each gap matrix in the raw and the within-task form, with the exact $p$ of the same relabeling null.
A comparator describes how far text similarity alone reproduces the gap pattern.
It is not a member of the alignment family.
The first comparator is the unigram similarity of \cref{sec:alignment}.
It is the Jensen-Shannon divergence between a task's unigram distribution over ModernBERT token identities and a domain's, computed in bits with the five special identifiers dropped.
The divergence is negated, so that a larger value means more alike.
The second comparator is the embedding similarity, the cosine between two set vectors.
A text's vector is the last hidden state of ModernBERT-base averaged over its non-padding tokens after truncation at 512 tokens, and a set's vector is the unweighted mean of its texts' vectors.
Both use the same sampled text, 20,000 packed chunks per domain with a 2,000-chunk subsample for the embedding, drawn once without replacement under a fixed seed.
The domain samples are compared with every example of each task's own set, up to 2,000 embedded, over 60 pairs of ten tasks by six domains.

\section{Additional Results}
\label{app:results}

Every value quoted in \cref{sec:results} appears below with its test, together with the per-task and per-ordering scores that the main text summarizes.
A downstream gap is comparable only with gaps under the same fine-tuning protocol (\cref{app:evaluation}), which every table names.
Every score is in its task's metric (\cref{app:evaluation}).
A value written $a \pm b$ is a mean and its standard deviation over runs, and every interval is a 95\% interval.
In the tables of score gaps and correlations, a light blue cell holds a positive value and a light red cell a negative one.

\subsection{Held-Out Loss}
\label{app:results-loss}

\paragraph{Order and Composition}
\Cref{tab:decomposition} gives the rebalance effect and the order effect of \cref{app:statistics} at five seeds per ordering.
Together they make up the size-weighted held-out loss difference between the rebalanced overlapped ordering and the shuffle.
The rebalance effect is almost the same at both measurement points, whereas the order effect is about twice the rebalance effect at each domain's lowest loss and about 13 times it at the final measurement.
Both effects differ from zero at both points, and in all six rows of the upper two blocks the exact permutation $p$ is at its smallest attainable value.
At five runs with near-zero variance, the large Hedges $g$ values of the table say only that the groups do not overlap.
In the two-by-two block of \cref{tab:decomposition}, rebalancing raises the size-weighted loss more under the blocked order than under the shuffle at both measurement points, so the two changes interact.
Under the shuffle, rebalancing lowers the equal-weighted loss at both points.
This is because the four smallest domains gain the most positions and the fall in their losses is larger than the rise in the losses of web and Wikipedia.

The last block of \cref{tab:decomposition} gives five values of the order effect that differ in weighting or in corpus.
At the final measurement all five agree that blocking raises loss, whereas at each domain's lowest loss they do not agree in sign.
On the rebalanced corpus the equal-weighted value is $-0.042$ against the size-weighted $+0.169$.
Web sets the sign of the size-weighted value, because removing web and renormalizing over the remaining weight of 0.467 gives $-0.105$.
The near-zero equal-weighted value comes from cancellation between domains, because at that measurement point the six per-domain order effects run from $+0.408$ on web to $-0.237$ on arXiv, five of them at the smallest attainable $p$ of 0.00794 and Wikipedia at 0.944.

\begin{table*}[tp]
\centering
\small
\setlength{\tabcolsep}{4pt}
\small
\begin{tabular}{@{}>{\raggedright\arraybackslash}p{0.27\textwidth}llrrr@{}}
\toprule
Effect & Measurement & Estimate & Interval & Welch $p$ & Hedges $g$ \\
\midrule
total (rebalanced overlapped minus shuffle) & lowest & $+0.256$ & $[+0.232, +0.286]$ & $2.97 \times 10^{-5}$ & $+9.30$ \\
rebalance effect (rebalanced shuffle minus shuffle) & lowest & $+0.087$ & $[+0.078, +0.096]$ & $3.74 \times 10^{-7}$ & $+9.36$ \\
order effect (rebalanced overlapped minus rebalanced shuffle) & lowest & $+0.169$ & $[+0.146, +0.199]$ & $0.000248$ & $+6.23$ \\
\midrule
total (rebalanced overlapped minus shuffle) & final & $+1.270$ & $[+1.254, +1.287]$ & $3.10 \times 10^{-12}$ & $+77.48$ \\
rebalance effect (rebalanced shuffle minus shuffle) & final & $+0.089$ & $[+0.077, +0.100]$ & $8.94 \times 10^{-7}$ & $+7.69$ \\
order effect (rebalanced overlapped minus rebalanced shuffle) & final & $+1.181$ & $[+1.165, +1.198]$ & $4.31 \times 10^{-12}$ & $+71.87$ \\
\midrule
\multicolumn{2}{@{}l}{\itshape Two-by-two design} & lowest & final &  &  \\
\midrule
\multicolumn{2}{@{}>{\raggedright\arraybackslash}p{0.37\textwidth}}{order effect (20\% overlapped minus shuffle)} & $-0.049$ & $+0.870$ &  &  \\
\multicolumn{2}{@{}>{\raggedright\arraybackslash}p{0.37\textwidth}}{rebalance effect (rebalanced overlapped minus 20\% overlapped)} & $+0.305$ & $+0.400$ &  &  \\
\multicolumn{2}{@{}>{\raggedright\arraybackslash}p{0.37\textwidth}}{interaction (difference between the two order effects)} & $+0.218$ & $+0.312$ &  &  \\
\multicolumn{2}{@{}>{\raggedright\arraybackslash}p{0.37\textwidth}}{rebalance effect (rebalanced shuffle minus shuffle), equal-weighted} & $-0.061$ & $-0.059$ &  &  \\
\midrule
\multicolumn{2}{@{}l}{\itshape Order effect under other choices} & lowest & final &  &  \\
\midrule
\multicolumn{2}{@{}>{\raggedright\arraybackslash}p{0.37\textwidth}}{size-weighted (rebalanced corpus)} & $+0.169$ & $+1.181$ &  &  \\
\multicolumn{2}{@{}>{\raggedright\arraybackslash}p{0.37\textwidth}}{equal-weighted (rebalanced corpus)} & $-0.042$ & $+0.966$ &  &  \\
\multicolumn{2}{@{}>{\raggedright\arraybackslash}p{0.37\textwidth}}{size-weighted, web removed (rebalanced corpus)} & $-0.105$ & $+1.142$ &  &  \\
\multicolumn{2}{@{}>{\raggedright\arraybackslash}p{0.37\textwidth}}{code-ending blocked minus shuffle, size-weighted (domain-imbalanced corpus)} & $-0.057$ to $-0.049$ & $+0.852$ to $+0.934$ &  &  \\
\multicolumn{2}{@{}>{\raggedright\arraybackslash}p{0.37\textwidth}}{smallest-first minus shuffle, size-weighted (domain-imbalanced corpus)} & $+0.048$ & $+0.361$ &  &  \\
\bottomrule
\end{tabular}

\caption{Order and rebalance effects in held-out loss at 19M. Rows without a stated weighting are size-weighted.}
\label{tab:decomposition}
\end{table*}

\paragraph{Forgetting by Domain}
The step at which each domain reaches its lowest loss agrees with the curves of \cref{fig:forgetting_curves}.
Under largest-first the six minima fall on average at steps 4,280, 5,600, 6,600, 7,400, 8,000 and 8,200, in block order, whereas under the shuffle and the rebalanced shuffle every domain reaches its lowest loss between steps 7,000 and 8,200.
Across the four orderings that end on the code block, the per-domain minimum falls inside that domain's own block in 120 of 120 cases, four orderings by five seeds by six domains.

\Cref{tab:forgetting_19m} gives the rise of each of the eight orderings of the domain-imbalanced and rebalanced corpora under both averages.
The rise of the shuffle and of the rebalanced shuffle is close to zero, whereas the four orderings that end on code and the rebalanced overlapped ordering have far larger rises.
The difference therefore holds on each corpus taken alone.
The size-weighted rise of smallest-first ($0.324$) is smaller than its equal-weighted rise ($0.622$), because its ending block is web, which ends near its lowest loss and holds 53.3\% of the size-weighted average.
Under equal weighting, the rise of the rebalanced overlapped ordering is larger than the rises of the code-ending orderings of the domain-imbalanced corpus.
On the rebalanced corpus the Wikipedia, books, Stack Exchange and arXiv blocks are longer and end earlier in the schedule, which leaves more training after each of them.

\begin{table*}[tp]
\centering
\small
\small
\begin{tabular}{lllll}
\toprule
Ordering & Corpus & Block structure & Size-weighted rise & Equal-weighted rise \\
\midrule
shuffle & domain-imbalanced & shuffled & $0.010 \pm 0.004$ & $0.011 \pm 0.005$ \\
largest-first & domain-imbalanced & blocked & $0.995 \pm 0.022$ & $0.843 \pm 0.021$ \\
smallest-first & domain-imbalanced & blocked & $0.324 \pm 0.008$ & $0.622 \pm 0.025$ \\
overlapped 10\% & domain-imbalanced & blocked & $0.949 \pm 0.030$ & $0.788 \pm 0.015$ \\
overlapped 20\% & domain-imbalanced & blocked & $0.929 \pm 0.018$ & $0.765 \pm 0.010$ \\
overlapped 30\% & domain-imbalanced & blocked & $0.912 \pm 0.007$ & $0.743 \pm 0.009$ \\
rebalanced shuffle & rebalanced & shuffled & $0.012 \pm 0.004$ & $0.013 \pm 0.006$ \\
rebalanced overlapped & rebalanced & blocked & $1.025 \pm 0.020$ & $1.022 \pm 0.008$ \\
\bottomrule
\end{tabular}

\caption{Rise of the eight orderings of the domain-imbalanced and rebalanced corpora at 19M.}
\label{tab:forgetting_19m}
\end{table*}

The effect holds on the equal-size corpus, where every domain has the same number of chunks and nothing repeats.
There the blocked ordering has a rise of $0.743$ against $0.007$ for the shuffle under either average, at twenty seeds per ordering.
\Cref{tab:mechanism} gives the difference between the blocked ordering and the shuffle at each domain's lowest loss and at the final measurement, with its interval.
Its permutation $p$ at each domain's lowest loss, $5.00 \times 10^{-6}$, is sampled from 200,000 draws (\cref{app:statistics}), which resolve no smaller value.

\paragraph{Block Structure and Spacing}
\Cref{tab:mechanism} reports the block, spacing and interaction contrasts of the four block-and-spacing orderings (\cref{app:statistics}) on the rebalanced corpus at five runs per ordering.
The two blocked orderings end at 4.000 and 4.024 in size-weighted held-out loss and the two shuffled orderings at 2.815 and 2.829.
The exact $p$ of the block effect is at its smallest attainable value.
The interaction is small and its interval includes zero, so the block effect can be interpreted on its own.
The interval of the spacing effect excludes zero, but the exact test for spacing relabels runs across the two block levels.
With a block effect of about one in size-weighted held-out loss, most relabelings give a spacing difference at least as large as the observed one.
The exact test therefore cannot detect a spacing effect of this size.
The two clustered orderings also present on average 162 and 165 distinct chunks per 256-chunk step against 256 in the spread orderings, so the spacing estimate includes the gradient-diversity confound of \cref{app:statistics}.

The repeat-spacing orderings, in which every chunk of the equal-size corpus appears twice, avoid that confound (\cref{app:statistics}).
In this design neither the spacing effect nor the interaction is detected, and the block effect is again at its smallest attainable $p$ (\cref{tab:mechanism}).
The design resolves nothing finer than the optimizer step, because both spacing levels are coarser than one step.

\begin{table*}[tp]
\centering
\small
\setlength{\tabcolsep}{4pt}
\small
\begin{tabular}{@{}>{\raggedright\arraybackslash}p{0.27\textwidth}>{\raggedright\arraybackslash}p{0.25\textwidth}rlr@{}}
\toprule
Effect & Measurement & Estimate & 95\% interval & Permutation $p$ \\
\midrule
Order effect, equal-size corpus & blocked minus shuffle, lowest & $+0.228$ & $[+0.215, +0.243]$ & $5.00 \times 10^{-6}$ \\
Order effect, equal-size corpus & blocked minus shuffle, final & $+0.965$ & $[+0.951, +0.978]$ & $5.00 \times 10^{-6}$ \\
Block effect & rebalanced corpus, final & $+1.189$ & $[+1.176, +1.203]$ & $1.08 \times 10^{-5}$ \\
Spacing effect & rebalanced corpus, final & $-0.019$ & $[-0.028, -0.009]$ & $0.672$ \\
Interaction & rebalanced corpus, final & $-0.010$ & $[-0.025, +0.010]$ & $0.870$ \\
Block effect, repeat-spacing design & equal-size corpus, each chunk twice, final & $+0.930$ & $[+0.905, +0.957]$ & $1.08 \times 10^{-5}$ \\
Spacing effect, repeat-spacing design & equal-size corpus, each chunk twice, final & $-0.012$ & $[-0.020, -0.004]$ & $0.734$ \\
Interaction, repeat-spacing design & equal-size corpus, each chunk twice, final & $-0.002$ & $[-0.016, +0.012]$ & $0.971$ \\
Shuffled-tail recovery & rise removed, five parents & $+0.824 \pm 0.017$ &  &  \\
Last-block-tail recovery & rise removed, five parents & $-0.116 \pm 0.020$ &  &  \\
Tail recovery difference & five against five, interval paired by shared parent, paired sign-flip $p$ $0.0625$ & $+0.940$ & $[+0.935, +0.947]$ & $0.00794$ \\
\bottomrule
\end{tabular}

\caption{Order, block, spacing and tail effects in size-weighted held-out loss at 19M.}
\label{tab:mechanism}
\end{table*}

\paragraph{Block Position}
\Cref{tab:position_19m} compares each domain's held-out loss under largest-first and under smallest-first, which place its block at two positions in the schedule.
At each domain's lowest loss the earlier position has the higher loss in all six domains, and all six comparisons reach the smallest attainable $p$ of 0.00794.
At the final measurement the earlier position has the higher loss in four of the six domains, whereas for Wikipedia and books the later position has the higher loss.

In the position regression of \cref{app:position-regressions}, the coefficient on block position is $-0.800$ and the coefficient on corpus share $-0.392$, with two-sided $p$ of $5.62 \times 10^{-8}$ and 0.0537 respectively.
Centering each ordering on its own mean gives $-0.704$ at $4.38 \times 10^{-5}$ for block position and $-0.313$ at 0.141 for corpus share.
Fitted over the six group orderings, the group-position model of \cref{app:position-regressions} gives a coefficient of $-0.371$ on final loss per group position, with an interval of $-0.672$ to $-0.070$ at $p$ 0.0224.
A group trained one position later therefore has a lower final held-out loss.
\Cref{tab:position_scale} gives that coefficient at all three sizes.

\begin{table*}[tp]
\centering
\small
\small
\begin{tabular}{lrrrrrrc}
\toprule
Domain & Position & Position & Loss against & Loss against & Change & Change & Seeds \\
 & largest-first & smallest-first & shuffle, later & shuffle, earlier & at lowest & at final & agreeing \\
\midrule
Web & 0.27 & 0.73 & $-0.070$ & $+0.063$ & $+0.134$ & $+1.121$ & 5 of 5 \\
Wiki & 0.61 & 0.39 & $-0.111$ & $+0.007$ & $+0.117$ & $-0.736$ & 5 of 5 \\
Books & 0.74 & 0.26 & $-0.235$ & $-0.016$ & $+0.219$ & $-0.122$ & 5 of 5 \\
StackEx & 0.85 & 0.15 & $-0.136$ & $+0.202$ & $+0.338$ & $+0.030$ & 5 of 5 \\
arXiv & 0.93 & 0.07 & $-0.356$ & $+0.368$ & $+0.724$ & $+1.114$ & 5 of 5 \\
Code & 0.98 & 0.02 & $-0.148$ & $+1.063$ & $+1.211$ & $+1.978$ & 5 of 5 \\
\bottomrule
\end{tabular}

\caption{Held-out loss of each domain at its two block positions at 19M. Loss against shuffle is at the domain's lowest loss, and seeds agreeing counts the seeds whose change there is positive.}
\label{tab:position_19m}
\end{table*}

\begin{figure*}[tp]
\centering
\includegraphics[width=\textwidth]{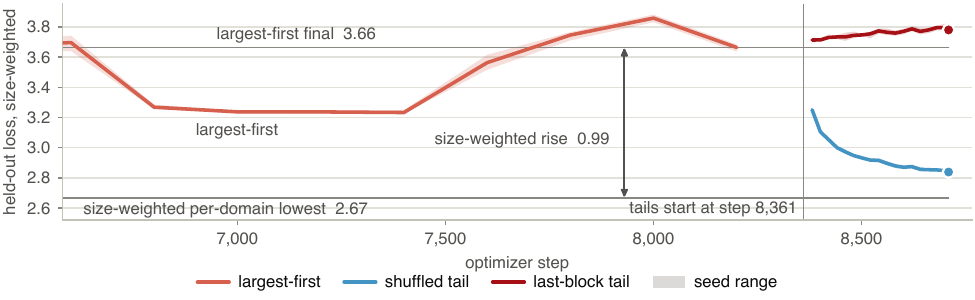}
\caption{Size-weighted held-out loss of the largest-first parent and its two tails over the closing steps at 19M.}
\label{fig:tail_remedy}
\end{figure*}

\paragraph{Tail Recoveries}
Each tail is measured against the size-weighted rise that largest-first ends with, $0.995$.
\Cref{tab:mechanism} gives the recoveries.
\Cref{fig:tail_remedy} shows the size-weighted held-out loss over the closing steps of the parent and of both tails.
Over its 348 steps, from step 8,361 to step 8,709, the shuffled tail lowers the size-weighted rise by $0.824 \pm 0.017$, as mean and standard deviation over the five parent runs.
This reduction is $0.829 \pm 0.011$ of each parent's own rise.
On the same five checkpoints, the last-block tail of the same length adds $0.116 \pm 0.020$ to the rise.
The difference between the two tails is $+0.940$, with a paired interval of $+0.935$ to $+0.947$.
Treated as unpaired, the ten runs give an exact permutation $p$ at its smallest attainable value of 0.00794.
The exact sign-flip test that pairs the two tails sharing a parent reaches its smallest attainable value of 0.0625, because all five pairs differ in the same direction.
Both tails start from the same checkpoints and add the same number of steps over chunks of the parent's corpus (\cref{app:orderings}), so the two differ only in content.
\Cref{app:results-downstream} follows both into the two downstream evaluations.

\subsection{Downstream Scores}
\label{app:results-downstream}

\paragraph{Fine-Tuned Scores}
The six orderings of \cref{sec:division} are permutations of the same chunks.
We compare their fine-tuned scores in three sets, the three-rate search at five seeds and the four-rate search on the same five seeds and at seven seeds (\cref{app:evaluation}).
\Cref{tab:downstream_division} reports every test for the six tasks under the three-rate search and \cref{tab:downstream_division_four_rate} under the four-rate search.
\Cref{tab:per_ordering_downstream_19m} gives each ordering's score on each task under both evaluations, and \cref{fig:division_strip} shows the runs behind them.

On MNLI, SST-2 and CoLA the four code-ending orderings score below the shuffle in all three sets.
The gaps are closer to zero under the four-rate search.
The $F$ test detects a difference between the six orderings on SST-2 and CoLA in every set and on MNLI only under the three-rate search.
The code-ending grouping accounts for $0.78$ to $0.92$ of the between-ordering variation on these three tasks under the three-rate search and for $0.54$ to $0.76$ under the four-rate search.
The residual test detects a difference on no task under the three-rate search and on CoLA in both four-rate seed sets, where smallest-first scores above the shuffle.

Under the three-rate search the orderings together account for $0.640$ of the total variation in MNLI score, $0.508$ in SST-2 and $0.478$ in CoLA, against $0.227$, $0.160$ and $0.163$ on QQP, QNLI and STS-B.
On QQP and QNLI the six orderings score close together with small seed-to-seed variation.
Only the test of the code-ending gap relative to the shuffle detects a difference on either task, on QQP at five seeds under both searches.

Most of the variation between orderings on MNLI, SST-2 and CoLA comes from whether the run ends on the code block.
The two orderings that do not end on code, the shuffle and smallest-first, score above the other four on each of those three tasks in every set.
Within the code-ending group the orderings differ only in interpolation width (\cref{sec:design-orderings}), and within the other group the shuffle and smallest-first differ in whether the data is blocked.
Both properties therefore enter the residual.
The direction of the blocks also changes the ending block, so it cannot be separated from the grouping.

Under the three-rate search the code-ending gap is negative and detected on MNLI, SST-2, CoLA and QQP, whereas QNLI shows no detected change.
Under the four-rate search the gap is negative on the same five tasks, and it is detected on QQP and CoLA on the same five seeds and on none of them at seven seeds.
With the six tasks treated as one family, the code-ending p-values of MNLI and SST-2 stay below 0.05 after Holm's correction~\citep{Holm_1979_Sequential} under the three-rate search and under the frozen evaluation at five seeds.
The corrected p-value of QQP stays below that level under the three-rate search only.
The corrected p-value of CoLA is above it under both, at $0.0969$ under the three-rate search and $0.129$ under the frozen evaluation.
At seven seeds, only the frozen code-ending p-value of SST-2 stays below 0.05 after the correction.
Under the four-rate search, no corrected code-ending p-value is below that level in either seed set.

On STS-B the code-ending gap is opposite in sign to the other five tasks under both searches.
Under the three-rate search it is $+0.041$, mostly because one shuffle run scores far below the other four.
Under the four-rate search it is $+0.013$ on the same five seeds and $+0.021$ at seven seeds, where the test of the code-ending gap detects it.

\begin{table*}[tp]
\centering
\small
\small
\begin{tabular}{llrrrrrr}
\toprule
Task & Metric & Shuffle & $F$ test & Code-ending & Permutation & Share of & Residual \\
 &  & mean & $p$ & gap & $p$ & variation & $p$ \\
\midrule
\multicolumn{8}{@{}l}{\itshape Fine-tuned evaluation, three-rate search, five seeds} \\
MNLI & accuracy & $0.724 \pm 0.004$ & $9.49 \times 10^{-5}$ & \cellcolor{tableneg}$-0.007$ & $0.000414$ & 0.920 & 0.505 \\
QQP & F1 & $0.828 \pm 0.004$ & $0.256$ & \cellcolor{tableneg}$-0.004$ & $0.00314$ & 0.608 & 0.605 \\
SST-2 & accuracy & $0.847 \pm 0.005$ & $0.00295$ & \cellcolor{tableneg}$-0.016$ & $0.00273$ & 0.792 & 0.302 \\
QNLI & accuracy & $0.814 \pm 0.004$ & $0.488$ & \cellcolor{tableneg}$-0.002$ & $0.462$ & 0.284 & 0.526 \\
CoLA & Matthews & $0.172 \pm 0.032$ & $0.00557$ & \cellcolor{tableneg}$-0.041$ & $0.0323$ & 0.784 & 0.343 \\
STS-B & Spearman & $0.624 \pm 0.084$ & $0.475$ & \cellcolor{tablepos}$+0.041$ & $0.118$ & 0.329 & 0.545 \\
\midrule
\multicolumn{8}{@{}l}{\itshape Frozen evaluation, five seeds} \\
MNLI & accuracy & $0.502 \pm 0.002$ & $0.0644$ & \cellcolor{tableneg}$-0.007$ & $0.00403$ & 0.916 & 0.904 \\
QQP & F1 & $0.687 \pm 0.006$ & $0.252$ & \cellcolor{tableneg}$-0.006$ & $0.198$ & 0.694 & 0.704 \\
SST-2 & accuracy & $0.756 \pm 0.015$ & $0.00111$ & \cellcolor{tableneg}$-0.023$ & $0.000659$ & 0.964 & 0.897 \\
QNLI & accuracy & $0.682 \pm 0.009$ & $0.941$ & \cellcolor{tableneg}$-0.003$ & $0.519$ & 0.240 & 0.920 \\
CoLA & Matthews & $0.130 \pm 0.030$ & $0.0418$ & \cellcolor{tableneg}$-0.055$ & $0.0323$ & 0.895 & 0.832 \\
STS-B & Spearman & $0.509 \pm 0.060$ & $0.956$ & \cellcolor{tablepos}$+0.013$ & $0.651$ & 0.637 & 0.983 \\
\midrule
\multicolumn{8}{@{}l}{\itshape Frozen evaluation, seven seeds} \\
MNLI & accuracy & $0.500 \pm 0.004$ & $0.0246$ & \cellcolor{tableneg}$-0.005$ & $0.0302$ & 0.825 & 0.633 \\
QQP & F1 & $0.686 \pm 0.006$ & $0.0729$ & \cellcolor{tableneg}$-0.004$ & $0.221$ & 0.597 & 0.362 \\
SST-2 & accuracy & $0.758 \pm 0.014$ & $0.000129$ & \cellcolor{tableneg}$-0.023$ & $0.000160$ & 0.984 & 0.968 \\
QNLI & accuracy & $0.681 \pm 0.008$ & $0.871$ & \cellcolor{tableneg}$-0.001$ & $0.836$ & 0.033 & 0.781 \\
CoLA & Matthews & $0.119 \pm 0.031$ & $0.0242$ & \cellcolor{tableneg}$-0.047$ & $0.0214$ & 0.811 & 0.597 \\
STS-B & Spearman & $0.511 \pm 0.068$ & $0.625$ & \cellcolor{tablepos}$+0.019$ & $0.437$ & 0.579 & 0.829 \\
\bottomrule
\end{tabular}

\caption{The six orderings of \cref{sec:division} on the six GLUE tasks at 19M, with the tests of \cref{app:statistics}.}
\label{tab:downstream_division}
\end{table*}

\begin{table*}[tp]
\centering
\small
\small
\begin{tabular}{llrrrrrr}
\toprule
Task & Metric & Shuffle & $F$ test & Code-ending & Permutation & Share of & Residual \\
 &  & mean & $p$ & gap & $p$ & variation & $p$ \\
\midrule
\multicolumn{8}{@{}l}{\itshape Four-rate search, the same five seeds} \\
MNLI & accuracy & $0.746$ & $0.807$ & \cellcolor{tableneg}$-0.002$ & $0.211$ & 0.750 & 0.965 \\
QQP & F1 & $0.845$ & $0.302$ & \cellcolor{tableneg}$-0.002$ & $0.0244$ & 0.670 & 0.714 \\
SST-2 & accuracy & $0.872$ & $0.0231$ & \cellcolor{tableneg}$-0.006$ & $0.267$ & 0.577 & 0.182 \\
QNLI & accuracy & $0.822$ & $0.473$ & \cellcolor{tableneg}$-0.002$ & $0.525$ & 0.645 & 0.795 \\
CoLA & Matthews & $0.244$ & $5.67 \times 10^{-5}$ & \cellcolor{tableneg}$-0.032$ & $0.0206$ & 0.756 & 0.0496 \\
STS-B & Spearman & $0.737$ & $0.749$ & \cellcolor{tablepos}$+0.013$ & $0.229$ & 0.115 & 0.674 \\
\midrule
\multicolumn{8}{@{}l}{\itshape Four-rate search, seven seeds} \\
MNLI & accuracy & $0.744$ & $0.740$ & \cellcolor{tableneg}$-0.001$ & $0.586$ & 0.542 & 0.868 \\
QQP & F1 & $0.844$ & $0.246$ & \cellcolor{tableneg}$-0.001$ & $0.173$ & 0.575 & 0.567 \\
SST-2 & accuracy & $0.871$ & $0.0111$ & \cellcolor{tableneg}$-0.004$ & $0.285$ & 0.565 & 0.131 \\
QNLI & accuracy & $0.822$ & $0.0681$ & \cellcolor{tableneg}$-0.002$ & $0.265$ & 0.721 & 0.537 \\
CoLA & Matthews & $0.237$ & $6.73 \times 10^{-6}$ & \cellcolor{tableneg}$-0.024$ & $0.0525$ & 0.689 & 0.0120 \\
STS-B & Spearman & $0.729$ & $0.352$ & \cellcolor{tablepos}$+0.021$ & $0.0332$ & 0.229 & 0.368 \\
\bottomrule
\end{tabular}

\caption{The tests of \cref{tab:downstream_division} under the four-rate search.}
\label{tab:downstream_division_four_rate}
\end{table*}

\begin{table*}[tp]
\centering
\small
\small
\begin{tabular}{@{}lrrrrrr@{}}
\toprule
Ordering & MNLI & QQP & SST-2 & QNLI & CoLA & STS-B \\
 & accuracy & F1 & accuracy & accuracy & Matthews & Spearman \\
\midrule
\multicolumn{7}{@{}l}{\itshape Fine-tuned evaluation, three-rate search} \\
shuffle & $0.724{\pm}0.004$ & $0.828{\pm}0.004$ & $0.847{\pm}0.005$ & $0.814{\pm}0.004$ & $0.172{\pm}0.032$ & $0.624{\pm}0.084$ \\
largest-first & $0.718{\pm}0.004$ & $0.823{\pm}0.002$ & $0.827{\pm}0.012$ & $0.808{\pm}0.007$ & $0.121{\pm}0.044$ & $0.666{\pm}0.043$ \\
smallest-first & $0.727{\pm}0.003$ & $0.825{\pm}0.005$ & $0.846{\pm}0.008$ & $0.815{\pm}0.003$ & $0.204{\pm}0.033$ & $0.652{\pm}0.073$ \\
overlapped 10\% & $0.718{\pm}0.002$ & $0.823{\pm}0.004$ & $0.839{\pm}0.003$ & $0.814{\pm}0.008$ & $0.116{\pm}0.039$ & $0.662{\pm}0.062$ \\
overlapped 20\% & $0.715{\pm}0.004$ & $0.824{\pm}0.002$ & $0.830{\pm}0.009$ & $0.813{\pm}0.006$ & $0.143{\pm}0.039$ & $0.637{\pm}0.023$ \\
overlapped 30\% & $0.716{\pm}0.004$ & $0.824{\pm}0.001$ & $0.831{\pm}0.012$ & $0.812{\pm}0.003$ & $0.146{\pm}0.022$ & $0.693{\pm}0.015$ \\
rebalanced shuffle & $0.720{\pm}0.002$ & $0.823{\pm}0.002$ & $0.835{\pm}0.009$ & $0.807{\pm}0.007$ & $0.171{\pm}0.039$ & $0.565{\pm}0.088$ \\
rebalanced overlapped & $0.707{\pm}0.004$ & $0.819{\pm}0.004$ & $0.811{\pm}0.010$ & $0.804{\pm}0.004$ & $0.132{\pm}0.018$ & $0.659{\pm}0.034$ \\
\midrule
\multicolumn{7}{@{}l}{\itshape Frozen evaluation} \\
shuffle & $0.502{\pm}0.002$ & $0.687{\pm}0.006$ & $0.756{\pm}0.015$ & $0.682{\pm}0.009$ & $0.130{\pm}0.030$ & $0.509{\pm}0.060$ \\
largest-first & $0.495{\pm}0.007$ & $0.686{\pm}0.012$ & $0.737{\pm}0.014$ & $0.682{\pm}0.002$ & $0.092{\pm}0.025$ & $0.530{\pm}0.060$ \\
smallest-first & $0.505{\pm}0.013$ & $0.692{\pm}0.010$ & $0.759{\pm}0.014$ & $0.680{\pm}0.009$ & $0.148{\pm}0.013$ & $0.497{\pm}0.052$ \\
overlapped 10\% & $0.496{\pm}0.007$ & $0.680{\pm}0.008$ & $0.731{\pm}0.011$ & $0.679{\pm}0.009$ & $0.070{\pm}0.061$ & $0.524{\pm}0.081$ \\
overlapped 20\% & $0.494{\pm}0.003$ & $0.679{\pm}0.007$ & $0.733{\pm}0.007$ & $0.677{\pm}0.011$ & $0.062{\pm}0.057$ & $0.510{\pm}0.059$ \\
overlapped 30\% & $0.493{\pm}0.004$ & $0.682{\pm}0.010$ & $0.731{\pm}0.010$ & $0.680{\pm}0.009$ & $0.075{\pm}0.068$ & $0.523{\pm}0.034$ \\
rebalanced shuffle & $0.493{\pm}0.003$ & $0.683{\pm}0.009$ & $0.745{\pm}0.014$ & $0.672{\pm}0.012$ & $0.110{\pm}0.036$ & $0.444{\pm}0.106$ \\
rebalanced overlapped & $0.484{\pm}0.005$ & $0.680{\pm}0.009$ & $0.702{\pm}0.017$ & $0.679{\pm}0.006$ & $0.061{\pm}0.035$ & $0.512{\pm}0.032$ \\
\bottomrule
\end{tabular}

\caption{Scores of the eight orderings of the domain-imbalanced and rebalanced corpora at 19M.}
\label{tab:per_ordering_downstream_19m}
\end{table*}

\paragraph{Domain-Matched Tasks}
Of the four domain-matched tasks, which are scored under the three-rate search, only arXiv topic classification shows a detected code-ending gap.
On the same twenty runs against five, the four code-ending orderings score $+0.003$ accuracy above the shuffle on that task, at a $p$ of $0.0175$.
These are the orderings that train the arXiv block immediately before the code block.
With smallest-first added to the baseline, twenty runs against ten, the second test of \cref{app:statistics} gives a gap of $+0.004$ accuracy at a $p$ below $0.0001$.
The grouping accounts for $0.80$ of the variation.
SciCite, BoolQ and defect detection show no detected difference on the twenty-against-five test.
After Holm's correction over the seven contrasts of each task, one for each other ordering of \cref{tab:per_ordering_downstream_19m}, no single ordering differs from the shuffle on any of the four tasks.
\Cref{tab:cross_domain} gives all four tasks.

The six group orderings give one more test of these tasks (\cref{app:orderings}).
For each of the three groups, we take the mean of the six runs of the two orderings that end on it minus the mean of the twelve runs of the other four, under the fixed rate.
Each difference has a two-sided exact permutation $p$ over 18,564 relabelings.
When the general group ends the run, so that Wikipedia trains last, the difference is $+0.012$ accuracy on BoolQ at $p$ 0.0125 and $-0.002$ on arXiv topic classification at 0.0133.
It is $-0.010$ on BoolQ at 0.0330 when the discussion group ends the run, and $+0.002$ on arXiv topic classification at 0.0136 when the technical group ends it.
No other difference on the four tasks has a $p$ below 0.05.

\begin{table*}[tp]
\centering
\small
\small
\begin{tabular}{llrrrrc}
\toprule
Task & Metric & Shuffle mean & Code-ending gap & Exact $p$ & Relabelings & \shortstack[c]{Below alpha\\after Holm} \\
\midrule
arXiv topic & accuracy & $0.707 \pm 0.002$ & \cellcolor{tablepos}$+0.003$ & $0.0175$ & 53,130 & 0 of 7 \\
SciCite & macro F1 & $0.802 \pm 0.003$ & \cellcolor{tableneg}$-0.007$ & $0.141$ & 53,130 & 0 of 7 \\
BoolQ & accuracy & $0.651 \pm 0.005$ & \cellcolor{tablepos}$+0.001$ & $0.847$ & 53,130 & 0 of 7 \\
defect detection & accuracy & $0.628 \pm 0.011$ & \cellcolor{tableneg}$-0.001$ & $0.757$ & 53,130 & 0 of 7 \\
\bottomrule
\end{tabular}

\caption{The code-ending gap on the four domain-matched tasks at 19M under the three-rate search.}
\label{tab:cross_domain}
\end{table*}

\paragraph{Single Orderings}
There are thirty single-ordering comparisons, each of the five non-shuffle orderings against the shuffle on the six GLUE tasks, by exact permutation at seven seeds under the four-rate search (\cref{tab:single_ordering}).
Two of the thirty have a $p$ below $0.05$, both for smallest-first, on SST-2 and on CoLA.
On CoLA the $p$ is the smallest attainable value for seven runs against seven.

\begin{table*}[tp]
\centering
\small
\small
\begin{tabular}{lrrrrr}
\toprule
Task & largest-first & smallest-first & overlapped 10\% & overlapped 20\% & overlapped 30\% \\
\midrule
MNLI & \cellcolor{tableneg}$-0.001$ ($0.592$) & \cellcolor{tablepos}$+0.002$ ($0.547$) & $0.000$ ($1.00$) & \cellcolor{tableneg}$-0.001$ ($0.781$) & \cellcolor{tableneg}$-0.002$ ($0.322$) \\
QQP & \cellcolor{tableneg}$-0.001$ ($0.415$) & \cellcolor{tablepos}$+0.001$ ($0.727$) & \cellcolor{tableneg}$-0.002$ ($0.269$) & \cellcolor{tableneg}$-0.002$ ($0.127$) & $0.000$ ($0.872$) \\
SST-2 & \cellcolor{tableneg}$-0.006$ ($0.383$) & \cellcolor{tablepos}$+0.010$ ($0.0321$) & \cellcolor{tableneg}$-0.001$ ($0.926$) & \cellcolor{tableneg}$-0.009$ ($0.0559$) & \cellcolor{tableneg}$-0.002$ ($0.546$) \\
QNLI & \cellcolor{tableneg}$-0.002$ ($0.466$) & \cellcolor{tablepos}$+0.004$ ($0.0740$) & \cellcolor{tableneg}$-0.002$ ($0.516$) & \cellcolor{tableneg}$-0.002$ ($0.195$) & \cellcolor{tableneg}$-0.002$ ($0.318$) \\
CoLA & \cellcolor{tableneg}$-0.026$ ($0.104$) & \cellcolor{tablepos}$+0.054$ ($0.000583$) & \cellcolor{tableneg}$-0.030$ ($0.111$) & \cellcolor{tableneg}$-0.018$ ($0.272$) & \cellcolor{tableneg}$-0.021$ ($0.208$) \\
STS-B & \cellcolor{tablepos}$+0.025$ ($0.216$) & \cellcolor{tablepos}$+0.024$ ($0.259$) & \cellcolor{tablepos}$+0.026$ ($0.206$) & \cellcolor{tablepos}$+0.013$ ($0.463$) & \cellcolor{tablepos}$+0.021$ ($0.301$) \\
\bottomrule
\end{tabular}

\caption{Gap of each single ordering against the shuffle at 19M under the four-rate search, with the exact permutation $p$ in parentheses.}
\label{tab:single_ordering}
\end{table*}

\paragraph{Frozen Scores}
Under the frozen evaluation of \cref{app:evaluation} the $F$ test detects a difference between the six orderings on SST-2 and CoLA at five seeds and on MNLI, SST-2 and CoLA at seven seeds.
At five seeds the orderings together account for $0.336$ of the total variation in MNLI score, $0.550$ in SST-2 and $0.365$ in CoLA.
The code-ending grouping accounts for most of the between-ordering variation on the three tasks in both seed sets, and no residual difference is detected (\cref{tab:downstream_division}).

At five seeds the frozen code-ending gap about equals the three-rate gap on MNLI and lies further from zero than under either search on QQP, SST-2 and CoLA (\cref{tab:downstream_division}).
The STS-B gap stays positive.
In both seed sets the permutation $p$ of the frozen gap is below $0.05$ on MNLI, SST-2 and CoLA and above it on the other three tasks.
Relative to its own baseline, CoLA's frozen gap is about two fifths of the shuffle's frozen score of $0.130$.
Under fine-tuning that share is smaller, with a shuffle score of $0.172$ under the three-rate search and $0.244$ under the four-rate search on the same five seeds.
QNLI shows no detected difference under either evaluation (\cref{tab:downstream_division}).

In the lower block of \cref{tab:per_ordering_downstream_19m}, smallest-first is the only ordering that scores above the shuffle on MNLI, QQP, SST-2 and CoLA.
The orderings that end on code score lowest on SST-2 and CoLA, the two tasks with the most negative fine-tuned code-ending gaps.
Measured against the seven-seed shuffle, the four-rate fine-tuned gaps and the frozen gaps correlate at $0.78$ over $144$ ordering-and-task pairs.
The pairs cover the six GLUE tasks for the twenty-four orderings of \cref{tab:orderings} that are not the shuffle, a domain tail or a moved-block ordering.
The correlation is also $0.78$ on CoLA and $0.79$ on MNLI, so the two evaluations largely agree on how an ordering changes a task's score.

\paragraph{Tails Under Both Evaluations}
\Cref{tab:tail_gaps} gives the gap of the largest-first parent and of its two tails against the seven-seed shuffle on MNLI, SST-2 and CoLA under both evaluations, each with the exact permutation $p$ of its own design, seven runs against seven for the parent and five against seven for each tail.
Under the four-rate search the parent's fine-tuned gaps are small, and after the shuffled tail all three are positive.
Both tails add 348 training steps that the baseline lacks.
Under fine-tuning only the shuffled tail scores at or above the baseline, whereas the last-block tail scores below it on all three tasks and adds to the rise in held-out loss (\cref{app:results-loss}).
Under the frozen evaluation the two tails rank in the same order.
After the last-block tail, the frozen gaps stay close to the parent's.

\begin{table*}[tp]
\centering
\small
\small
\begin{tabular}{llrrr}
\toprule
Task & Metric & Largest-first parent & Shuffled tail & Last-block tail \\
\midrule
\multicolumn{5}{@{}l}{\itshape Fine-tuned evaluation, four-rate search} \\
MNLI & accuracy & \cellcolor{tableneg}$-0.001$ ($0.592$) & \cellcolor{tablepos}$+0.003$ ($0.350$) & \cellcolor{tableneg}$-0.004$ ($0.280$) \\
SST-2 & accuracy & \cellcolor{tableneg}$-0.006$ ($0.383$) & \cellcolor{tablepos}$+0.004$ ($0.356$) & \cellcolor{tableneg}$-0.007$ ($0.176$) \\
CoLA & Matthews & \cellcolor{tableneg}$-0.026$ ($0.104$) & \cellcolor{tablepos}$+0.029$ ($0.157$) & \cellcolor{tableneg}$-0.040$ ($0.0328$) \\
\midrule
\multicolumn{5}{@{}l}{\itshape Frozen evaluation} \\
MNLI & accuracy & \cellcolor{tableneg}$-0.004$ ($0.184$) & \cellcolor{tablepos}$+0.008$ ($0.0126$) & \cellcolor{tableneg}$-0.004$ ($0.114$) \\
SST-2 & accuracy & \cellcolor{tableneg}$-0.021$ ($0.00816$) & $0.000$ ($0.982$) & \cellcolor{tableneg}$-0.027$ ($0.0189$) \\
CoLA & Matthews & \cellcolor{tableneg}$-0.023$ ($0.139$) & \cellcolor{tablepos}$+0.028$ ($0.117$) & \cellcolor{tableneg}$-0.034$ ($0.0783$) \\
\bottomrule
\end{tabular}

\caption{Gap against the shuffle of the largest-first parent and its two tails at 19M, with the exact permutation $p$ in parentheses.}
\label{tab:tail_gaps}
\end{table*}

\subsection{Alignment and the Larger Sizes}
\label{app:results-alignment}

\paragraph{Treatments and Gap Matrices}
Two treatments put a domain last, over 50 runs at 19M with five seeds per ending domain.
A domain tail appends 348 steps of one domain alone to five of the seven finished largest-first runs, and each tail continues the run of its own seed.
A moved-block ordering runs a full schedule of 8,361 steps with one domain's block moved to the end (\cref{app:orderings}).
These runs supply five ending domains under each treatment.
The last-block tail supplies the code ending of the domain-tail treatment and largest-first that of the moved-block treatment, so each of the six ending domains has five runs.
A gap matrix has one row per ending domain and one column per task, and each cell is the five-run mean minus the seven-seed shuffle under the fixed rate (\cref{app:evaluation}) in that task's metric.
The alignment tests use the 54 cells of the nine tasks in the task-domain dependence under fine-tuning and the 36 cells of the six GLUE tasks under the frozen evaluation.
\Cref{tab:template} lists the task-domain dependence of \cref{app:statistics}, and \cref{tab:gap_matrix_tail,tab:gap_matrix_ending} give the two fine-tuned gap matrices.
In the moved-block matrix the clearest departure from the general pattern is the books ending, which gives the lowest SST-2 and QNLI gaps of the six endings, $-0.011$ and $-0.007$.
The arXiv topic task has no column in the task-domain dependence.
Its gap for the arXiv ending is $+0.003$ accuracy under both treatments, at an exact two-sided $p$ of 0.00505 for the domain tails and 0.00631 for the moved-block orderings.

\begin{table*}[tp]
\centering
\small
\small
\begin{tabular}{lrrrrrrrrr}
\toprule
Domain & MNLI & QQP & SST-2 & QNLI & CoLA & STS-B & BoolQ & SciCite & \shortstack{defect\\detection} \\
\midrule
Web & \cellcolor{tablepos}$+$0.962 & \cellcolor{tablepos}$+$0.762 & \cellcolor{tablepos}$+$0.893 & \cellcolor{tablepos}$+$0.556 & \cellcolor{tablepos}$+$0.906 & \cellcolor{tableneg}$-$0.552 & \cellcolor{tableneg}$-$0.068 & \cellcolor{tablepos}$+$0.138 & \cellcolor{tableneg}$-$0.352 \\
Wiki & \cellcolor{tablepos}$+$0.863 & \cellcolor{tablepos}$+$0.911 & \cellcolor{tablepos}$+$0.878 & \cellcolor{tablepos}$+$0.524 & \cellcolor{tablepos}$+$0.775 & \cellcolor{tableneg}$-$0.647 & \cellcolor{tableneg}$-$0.071 & \cellcolor{tablepos}$+$0.388 & \cellcolor{tableneg}$-$0.105 \\
Books & \cellcolor{tablepos}$+$0.472 & \cellcolor{tablepos}$+$0.951 & \cellcolor{tablepos}$+$0.643 & \cellcolor{tablepos}$+$0.375 & \cellcolor{tablepos}$+$0.381 & \cellcolor{tableneg}$-$0.635 & \cellcolor{tableneg}$-$0.009 & \cellcolor{tablepos}$+$0.756 & \cellcolor{tablepos}$+$0.364 \\
StackEx & \cellcolor{tablepos}$+$0.331 & \cellcolor{tablepos}$+$0.900 & \cellcolor{tablepos}$+$0.535 & \cellcolor{tablepos}$+$0.299 & \cellcolor{tablepos}$+$0.229 & \cellcolor{tableneg}$-$0.598 & \cellcolor{tableneg}$-$0.014 & \cellcolor{tablepos}$+$0.807 & \cellcolor{tablepos}$+$0.470 \\
arXiv & \cellcolor{tableneg}$-$0.677 & \cellcolor{tablepos}$+$0.101 & \cellcolor{tableneg}$-$0.390 & \cellcolor{tableneg}$-$0.228 & \cellcolor{tableneg}$-$0.671 & \cellcolor{tablepos}$+$0.009 & \cellcolor{tablepos}$+$0.136 & \cellcolor{tablepos}$+$0.683 & \cellcolor{tablepos}$+$0.841 \\
Code & \cellcolor{tableneg}$-$0.812 & \cellcolor{tableneg}$-$0.150 & \cellcolor{tableneg}$-$0.579 & \cellcolor{tableneg}$-$0.397 & \cellcolor{tableneg}$-$0.837 & \cellcolor{tablepos}$+$0.144 & \cellcolor{tablepos}$+$0.050 & \cellcolor{tablepos}$+$0.466 & \cellcolor{tablepos}$+$0.752 \\
\bottomrule
\end{tabular}

\caption{The task-domain dependence, from the six orderings of \cref{sec:division} under the three-rate search.}%
\label{tab:template}
\end{table*}

\begin{table*}[tp]
\centering
\small
\setlength{\tabcolsep}{4pt}
\small
\begin{tabular}{lrrrrrrrrrr}
\toprule
Ending & MNLI & QQP & SST-2 & QNLI & CoLA & STS-B & \shortstack{arXiv\\topic} & BoolQ & SciCite & \shortstack{defect\\detection} \\
\midrule
Web & \cellcolor{tablepos}$+$0.004 & \cellcolor{tablepos}$+$0.002 & \cellcolor{tablepos}$+$0.012$^{\dagger}$ & 0.000 & \cellcolor{tablepos}$+$0.054$^{\dagger}$ & \cellcolor{tablepos}$+$0.034 & \cellcolor{tablepos}$+$0.001 & \cellcolor{tableneg}$-$0.001 & \cellcolor{tableneg}$-$0.001 & \cellcolor{tableneg}$-$0.001 \\
Wiki & \cellcolor{tablepos}$+$0.006 & \cellcolor{tablepos}$+$0.001 & \cellcolor{tableneg}$-$0.004 & \cellcolor{tablepos}$+$0.002 & \cellcolor{tablepos}$+$0.029 & \cellcolor{tablepos}$+$0.034 & 0.000 & \cellcolor{tablepos}$+$0.001 & \cellcolor{tableneg}$-$0.005 & \cellcolor{tablepos}$+$0.002 \\
Books & \cellcolor{tablepos}$+$0.004 & 0.000 & \cellcolor{tablepos}$+$0.002 & \cellcolor{tableneg}$-$0.003 & \cellcolor{tablepos}$+$0.039$^{\dagger}$ & \cellcolor{tablepos}$+$0.019 & \cellcolor{tablepos}$+$0.001 & \cellcolor{tableneg}$-$0.001 & \cellcolor{tablepos}$+$0.001 & \cellcolor{tableneg}$-$0.001 \\
StackEx & \cellcolor{tablepos}$+$0.005 & \cellcolor{tablepos}$+$0.002 & \cellcolor{tableneg}$-$0.004 & 0.000 & \cellcolor{tablepos}$+$0.013 & \cellcolor{tablepos}$+$0.017 & \cellcolor{tablepos}$+$0.004$^{\dagger}$ & \cellcolor{tableneg}$-$0.004 & \cellcolor{tableneg}$-$0.001 & \cellcolor{tableneg}$-$0.004 \\
arXiv & \cellcolor{tablepos}$+$0.001 & 0.000 & 0.000 & \cellcolor{tableneg}$-$0.002 & \cellcolor{tableneg}$-$0.027 & \cellcolor{tablepos}$+$0.023 & \cellcolor{tablepos}$+$0.003$^{\dagger}$ & \cellcolor{tableneg}$-$0.010$^{\dagger}$ & \cellcolor{tablepos}$+$0.006 & \cellcolor{tableneg}$-$0.008 \\
Code & \cellcolor{tableneg}$-$0.004 & \cellcolor{tableneg}$-$0.001 & \cellcolor{tableneg}$-$0.007 & \cellcolor{tableneg}$-$0.001 & \cellcolor{tableneg}$-$0.039$^{\dagger}$ & \cellcolor{tablepos}$+$0.024 & \cellcolor{tablepos}$+$0.002 & \cellcolor{tableneg}$-$0.009$^{\dagger}$ & \cellcolor{tableneg}$-$0.008 & \cellcolor{tableneg}$-$0.002 \\
\bottomrule
\end{tabular}

\caption{Fine-tuned gaps of the domain-tail treatment against the shuffle at 19M under the fixed rate. A dagger marks a two-sided exact $p$ below $0.05$.}%
\label{tab:gap_matrix_tail}
\end{table*}

\begin{table*}[tp]
\centering
\small
\setlength{\tabcolsep}{4pt}
\small
\begin{tabular}{lrrrrrrrrrr}
\toprule
Ending & MNLI & QQP & SST-2 & QNLI & CoLA & STS-B & \shortstack{arXiv\\topic} & BoolQ & SciCite & \shortstack{defect\\detection} \\
\midrule
Web & 0.000 & \cellcolor{tablepos}$+$0.001 & \cellcolor{tablepos}$+$0.002 & \cellcolor{tablepos}$+$0.006$^{\dagger}$ & \cellcolor{tablepos}$+$0.022 & \cellcolor{tablepos}$+$0.040 & \cellcolor{tableneg}$-$0.001 & \cellcolor{tablepos}$+$0.001 & \cellcolor{tableneg}$-$0.001 & \cellcolor{tableneg}$-$0.012 \\
Wiki & \cellcolor{tablepos}$+$0.003 & 0.000 & \cellcolor{tableneg}$-$0.002 & \cellcolor{tablepos}$+$0.001 & \cellcolor{tablepos}$+$0.021 & \cellcolor{tablepos}$+$0.028 & 0.000 & \cellcolor{tableneg}$-$0.001 & \cellcolor{tableneg}$-$0.009 & \cellcolor{tableneg}$-$0.006 \\
Books & \cellcolor{tablepos}$+$0.003 & \cellcolor{tableneg}$-$0.002 & \cellcolor{tableneg}$-$0.011$^{\dagger}$ & \cellcolor{tableneg}$-$0.007$^{\dagger}$ & \cellcolor{tablepos}$+$0.021 & \cellcolor{tablepos}$+$0.007 & \cellcolor{tableneg}$-$0.002 & \cellcolor{tableneg}$-$0.009$^{\dagger}$ & 0.000 & \cellcolor{tableneg}$-$0.004 \\
StackEx & \cellcolor{tablepos}$+$0.005$^{\dagger}$ & \cellcolor{tablepos}$+$0.002 & 0.000 & \cellcolor{tablepos}$+$0.001 & \cellcolor{tablepos}$+$0.031 & \cellcolor{tablepos}$+$0.021 & \cellcolor{tablepos}$+$0.001 & \cellcolor{tableneg}$-$0.010$^{\dagger}$ & \cellcolor{tablepos}$+$0.004 & \cellcolor{tableneg}$-$0.002 \\
arXiv & \cellcolor{tablepos}$+$0.005 & \cellcolor{tableneg}$-$0.002 & \cellcolor{tablepos}$+$0.002 & \cellcolor{tableneg}$-$0.003 & \cellcolor{tableneg}$-$0.024 & \cellcolor{tablepos}$+$0.016 & \cellcolor{tablepos}$+$0.003$^{\dagger}$ & 0.000 & 0.000 & \cellcolor{tableneg}$-$0.002 \\
Code & 0.000 & \cellcolor{tableneg}$-$0.002 & \cellcolor{tableneg}$-$0.004 & \cellcolor{tableneg}$-$0.002 & \cellcolor{tableneg}$-$0.034 & \cellcolor{tablepos}$+$0.025 & \cellcolor{tablepos}$+$0.001 & \cellcolor{tableneg}$-$0.010$^{\dagger}$ & \cellcolor{tableneg}$-$0.008 & \cellcolor{tableneg}$-$0.005 \\
\bottomrule
\end{tabular}

\caption{Fine-tuned gaps of the moved-block treatment against the shuffle at 19M under the fixed rate. A dagger marks a two-sided exact $p$ below $0.05$.}%
\label{tab:gap_matrix_ending}
\end{table*}

\paragraph{Alignment Under Fine-Tuning}
Under fine-tuning the domain-tail gap matrix correlates with the task-domain dependence at a raw $+0.132$ against a null mean of $-0.216$, so its tested component is $+0.348$.
The moved-block matrix gives a raw $+0.042$ against a null mean of $-0.242$ and a tested component of $+0.284$.
Of the 720 relabelings, 3 reach the domain-tail value and 6 the moved-block value, for exact one-sided $p$ of 0.00417 and 0.00833, and both are below the 0.025 that the Bonferroni correction of the two-member family gives each.
The within-task correlation, which \cref{sec:alignment} quotes, has the same exact $p$ as the raw value by the identity of \cref{app:statistics}.
\Cref{tab:alignment_19m} collects all four.

The null distribution is centered below zero under both treatments, because the gaps of some tasks have the same sign under every ending.
For example, STS-B scores above the baseline under all six endings of both treatments, although its column of the task-domain dependence predicts that most endings should lower it.
The within-task form removes this shift.
The 348 steps that each domain tail adds also move the center of the null.

\begin{table*}[tp]
\centering
\small
\small
\begin{tabular}{llrrrrr}
\toprule
Treatment & Evaluation & Raw $r$ & \shortstack[r]{Null\\mean} & \shortstack[r]{Tested\\component} & \shortstack[r]{Within-\\task $r$} & \shortstack[r]{Exact\\$p$} \\
\midrule
domain tail & fine-tuned & \cellcolor{tablepos}$+$0.132 & \cellcolor{tableneg}$-$0.216 & \cellcolor{tablepos}$+$0.348 & \cellcolor{tablepos}$+$0.499 & 0.00417 \\
domain tail & frozen & \cellcolor{tablepos}$+$0.419 & \cellcolor{tablepos}$+$0.036 & \cellcolor{tablepos}$+$0.383 & \cellcolor{tablepos}$+$0.448 & 0.0514 \\
moved-block ordering & fine-tuned & \cellcolor{tablepos}$+$0.042 & \cellcolor{tableneg}$-$0.242 & \cellcolor{tablepos}$+$0.284 & \cellcolor{tablepos}$+$0.431 & 0.00833 \\
moved-block ordering & frozen & \cellcolor{tablepos}$+$0.391 & \cellcolor{tablepos}$+$0.125 & \cellcolor{tablepos}$+$0.266 & \cellcolor{tablepos}$+$0.317 & 0.0153 \\
\bottomrule
\end{tabular}

\caption{Alignment with the task-domain dependence at 19M under the fixed rate.}
\label{tab:alignment_19m}
\end{table*}

\paragraph{Alignment Under the Frozen Evaluation}
Under the frozen evaluation the within-task alignment is smaller than under fine-tuning for both treatments, and its exact $p$ is below 0.025 only for the moved-block orderings.
The moved-block orderings give a within-task value of $+0.317$ and a raw value of $+0.391$, which 11 of 720 relabelings reach, an exact $p$ of 0.0153.
For the domain tails the within-task value is $+0.448$, and 37 of 720 relabelings reach the raw value of $+0.419$, an exact $p$ of 0.0514.
The domain-tail alignment is therefore detected under the fine-tuned evaluation alone.
The raw values are larger than under fine-tuning mainly because the frozen null distribution is centered higher (\cref{tab:alignment_19m}).

\paragraph{Agreement Between the Treatments}
The two fine-tuned gap matrices correlate at $+0.873$ over their 54 shared cells, and 9 of 720 relabelings of one matrix reach that value, an exact one-sided $p$ of 0.0125.
Six of the 54 cells still differ by more than twice the pooled standard error of the cell difference, and none of them is a CoLA cell.
The two treatments therefore differ on a few tasks, but a tail reproduces the direction of the gap pattern.

\paragraph{CoLA by Ending Domain}
Most of the alignment comes from CoLA, whose gap is positive for the web, Wikipedia, books and Stack Exchange endings and negative for the arXiv and code endings.
Under fine-tuning at the domain-tail treatment the gap ranges from $+0.054$ Matthews correlation for a web ending to $-0.039$ for code (\cref{tab:cola_by_ending}).
The moved-block treatment reproduces the sign of the CoLA gap for all six endings over a smaller range, but it orders the four positive endings differently, with the largest gap for Stack Exchange.
CoLA contributes $0.867$ of the within-task covariance behind the moved-block correlation.
Column-standardizing every task weights the nine tasks alike and leaves an alignment of $+0.339$ at an exact $p$ of 0.00556, below 0.025.
The seed-to-seed variation is wide relative to the gaps, so the six per-cell exact $p$ values at the domain-tail treatment run from $0.018$ to $0.468$.

\begin{table*}[tp]
\centering
\small
\begin{tabular}{lrrrr}
\toprule
Ending domain & 19M domain tail & 19M moved block & 76M & 150M \\
\midrule
web & \cellcolor{tablepos}$+$0.054$^{\dagger}$ & \cellcolor{tablepos}$+$0.022 & \cellcolor{tablepos}$+$0.027 & \cellcolor{tableneg}$-$0.011 \\
Wikipedia & \cellcolor{tablepos}$+$0.029 & \cellcolor{tablepos}$+$0.021 & \cellcolor{tableneg}$-$0.023 & \cellcolor{tableneg}$-$0.032 \\
books & \cellcolor{tablepos}$+$0.039$^{\dagger}$ & \cellcolor{tablepos}$+$0.021 & \cellcolor{tablepos}$+$0.017 & \cellcolor{tablepos}$+$0.052 \\
Stack Exchange & \cellcolor{tablepos}$+$0.013 & \cellcolor{tablepos}$+$0.031 & \cellcolor{tableneg}$-$0.021 & \cellcolor{tableneg}$-$0.064 \\
arXiv & \cellcolor{tableneg}$-$0.027 & \cellcolor{tableneg}$-$0.024 & \cellcolor{tableneg}$-$0.059 & \cellcolor{tableneg}$-$0.072 \\
code & \cellcolor{tableneg}$-$0.039$^{\dagger}$ & \cellcolor{tableneg}$-$0.034 & \cellcolor{tableneg}$-$0.039 & \cellcolor{tableneg}$-$0.124 \\
\bottomrule
\end{tabular}

\caption{The CoLA gap by ending domain at every size under the fixed rate. A dagger marks a two-sided exact $p$ below $0.05$.} %
\label{tab:cola_by_ending}
\end{table*}

\paragraph{Text-Similarity Comparators}
Unigram similarity between the ending domain and a task's text reproduces part of the pattern of the gap matrices, whereas embedding similarity does not.
Measured as the negated Jensen-Shannon divergence of \cref{app:statistics}, unigram similarity has a within-task correlation with the fine-tuned gap matrices of $+0.403$ for the domain tails and $+0.347$ for the moved-block orderings, at exact $p$ of 0.00139 and 0.00694.
The alignment itself is $+0.499$ and $+0.431$ in the same form.
Embedding similarity shows no detected relationship under either treatment, at $-0.106$ and $+0.098$ within task.
\Cref{tab:alignment_comparators} gives both measures in the raw and the within-task form under both treatments and both evaluations.

\begin{table*}[tp]
\centering
\small
\small
\begin{tabular}{lllrrrr}
\toprule
Treatment & Comparator & Evaluation & Cells & Raw $r$ & \shortstack[r]{Within-\\task $r$} & Exact $p$ \\
\midrule
domain tail & embedding similarity & fine-tuned & 54 & \cellcolor{tableneg}$-$0.154 & \cellcolor{tableneg}$-$0.106 & 0.654 \\
domain tail & embedding similarity & frozen & 36 & \cellcolor{tableneg}$-$0.094 & \cellcolor{tableneg}$-$0.091 & 0.693 \\
domain tail & unigram similarity & fine-tuned & 54 & \cellcolor{tablepos}$+$0.244 & \cellcolor{tablepos}$+$0.403 & 0.00139 \\
domain tail & unigram similarity & frozen & 36 & \cellcolor{tablepos}$+$0.133 & \cellcolor{tablepos}$+$0.149 & 0.199 \\
moved-block ordering & embedding similarity & fine-tuned & 54 & \cellcolor{tablepos}$+$0.017 & \cellcolor{tablepos}$+$0.098 & 0.350 \\
moved-block ordering & embedding similarity & frozen & 36 & \cellcolor{tablepos}$+$0.227 & \cellcolor{tablepos}$+$0.247 & 0.128 \\
moved-block ordering & unigram similarity & fine-tuned & 54 & \cellcolor{tablepos}$+$0.254 & \cellcolor{tablepos}$+$0.347 & 0.00694 \\
moved-block ordering & unigram similarity & frozen & 36 & \cellcolor{tablepos}$+$0.064 & \cellcolor{tablepos}$+$0.054 & 0.406 \\
\bottomrule
\end{tabular}

\caption{Unigram and embedding similarity against the gap matrices at 19M under the fixed rate.}
\label{tab:alignment_comparators}
\end{table*}

\paragraph{Design at 76M and 150M}
\Cref{app:orderings} defines the six group orderings and the shuffle trained at 76M and at 150M, and \cref{app:evaluation} gives the learning rates of the fixed-rate fine-tuning and of the frozen evaluation.
Three of these orderings reverse the two domains of their last group, so the six end on six distinct domains, whereas the six 19M group orderings end on three.
Each ordering is trained once, so every cell of a gap matrix at these sizes is one run against one shuffle run.

\paragraph{Forgetting at 76M and 150M}
Every domain trained before the last block ends the run above the lowest held-out loss it reached, and over the 24 cells at positions 1 to 4 the median rise lies far above the shuffle's range at both sizes (\cref{tab:scaleup_forgetting}).
The rise depends on where the block was trained.
Pooled two positions at a time, it is largest in the middle of the schedule and smallest at the end.
For positions 1 and 2, 3 and 4, and 5 and 6, the mean rises are $0.485$, $0.795$ and $0.310$ at 76M and $0.416$, $0.705$ and $0.278$ at 150M.
Position by position, the medians peak at position 3, fall at 4, rise again at 5 and fall almost to zero at 6.
The medians of the 19M group orderings, which end on three domains, follow the same shape and are higher than those at the larger sizes at positions 1 to 5.

\begin{table*}[tp]
\centering
\small
\begin{tabular}{lrrr}
\toprule
Block position & 19M median rise & 76M median rise & 150M median rise \\
\midrule
1 & 0.469 & 0.315 & 0.276 \\
2 & 0.766 & 0.659 & 0.611 \\
3 & 1.065 & 0.904 & 0.791 \\
4 & 0.759 & 0.605 & 0.535 \\
5 & 0.876 & 0.616 & 0.558 \\
6 & 0.016 & 0.023 & 0.023 \\
\midrule
positions 1 to 4 & 0.761 & 0.648 & 0.596 \\
shuffle, all six domains &  & 0.005 to 0.059 & 0.005 to 0.066 \\
\bottomrule
\end{tabular}

\caption{Median rise by block position over the group orderings of each size. The shuffle row omits 19M, where the shuffle is measured every 200 steps and the group orderings every 20.} %
\label{tab:scaleup_forgetting}
\end{table*}

\paragraph{Block Position at 76M and 150M}
At both sizes, a group's final loss falls as the group moves later in the schedule.
We fit the group-position model of \cref{app:position-regressions} at each size, at 19M on the 19M group orderings.
These keep the larger domain first in every group, whereas three of the larger-size orderings reverse their last group.
At all three sizes, training a group one position later lowers its final loss by a similar amount.
The three intervals of \cref{tab:position_scale} exclude zero and overlap.
In each of the six ending contrasts, one per group and size, a group's final loss is lower by $0.580$ to $0.869$ in the two orderings that end on it than in the other four.
Five of the contrasts have an exact two-sided $p$ of 0.0667, the smallest attainable value (\cref{app:statistics}), and the technical group at 76M has 0.133.
The rise, the coefficient and the ending contrast all come from the same group-ordering runs.

\begin{table*}[tp]
\centering
\small
\begin{tabular}{lrrl}
\toprule
Size & Coefficient & Standard error & 95\% interval \\
\midrule
19M & $-$0.371 & 0.127 & [$-$0.672, $-$0.070] \\
76M & $-$0.376 & 0.104 & [$-$0.621, $-$0.131] \\
150M & $-$0.355 & 0.101 & [$-$0.593, $-$0.118] \\
\bottomrule
\end{tabular}

\caption{Coefficient on group position in final held-out loss at each size. The 76M and 150M intervals measure lack of fit alone.}
\label{tab:position_scale}
\end{table*}

\paragraph{Alignment at 76M and 150M}
Under fine-tuning the within-task alignment with the 19M task-domain dependence is $+0.336$ at 76M and $+0.386$ at 150M over the same 54 cells, with exact one-sided $p$ of 0.0375 and 0.0486, both above the one-sided significance level of $0.025$.
CoLA contributes $0.956$ of the within-task covariance behind the value at 76M and $0.821$ at 150M.
Removing that column leaves $+0.033$ at $p$ 0.419 and $+0.230$ at 0.100.
Column-standardizing every task leaves $+0.048$ at 0.362 and $+0.249$ at 0.117.
The bootstrap intervals over task columns are $-0.217$ to $+0.586$ at 76M and $+0.091$ to $+0.566$ at 150M.

Under the frozen evaluation the values are $+0.128$ at $p$ 0.203 and $+0.372$ at 0.0792, both above the 0.025 level.
CoLA contributes $0.265$ and $0.687$ of the within-task covariance behind them.
The frozen values are positive at both sizes but smaller than under fine-tuning, most clearly at 76M.
\Cref{tab:scaleup_alignment} gives the four values, \cref{tab:cola_by_ending} the CoLA column behind them and \cref{tab:gap_matrix_76m,tab:gap_matrix_150m} the two fine-tuned gap matrices.

\begin{table*}[tp]
\centering
\small
\small
\begin{tabular}{llrrrrrl}
\toprule
Size & Evaluation & $r$ & \shortstack[r]{Exact\\$p$} & \shortstack[r]{CoLA\\share} & \shortstack[r]{Without\\CoLA} & \shortstack[r]{Column-\\standardized} & \shortstack[l]{Bootstrap\\interval} \\
\midrule
76M & fine-tuned & \cellcolor{tablepos}$+$0.336 & 0.0375 & 0.956 & \cellcolor{tablepos}$+$0.033 & \cellcolor{tablepos}$+$0.048 & [$-$0.217, $+$0.586] \\
76M & frozen & \cellcolor{tablepos}$+$0.128 & 0.203 & 0.265 & \cellcolor{tablepos}$+$0.127 & \cellcolor{tablepos}$+$0.330 & [$-$0.163, $+$0.553] \\
150M & fine-tuned & \cellcolor{tablepos}$+$0.386 & 0.0486 & 0.821 & \cellcolor{tablepos}$+$0.230 & \cellcolor{tablepos}$+$0.249 & [$+$0.091, $+$0.566] \\
150M & frozen & \cellcolor{tablepos}$+$0.372 & 0.0792 & 0.687 & \cellcolor{tablepos}$+$0.258 & \cellcolor{tablepos}$+$0.429 & [$+$0.035, $+$0.578] \\
\bottomrule
\end{tabular}

\caption{Within-task alignment with the 19M task-domain dependence at 76M and 150M under the fixed rate.}
\label{tab:scaleup_alignment}
\end{table*}

\begin{table*}[tp]
\centering
\small
\small
\begin{tabular}{lrrrrrrrrrr}
\toprule
Ending & MNLI & QQP & SST-2 & QNLI & CoLA & STS-B & \shortstack{arXiv\\topic} & BoolQ & SciCite & \shortstack{defect\\detection} \\
\midrule
Web & \cellcolor{tablepos}$+$0.013 & \cellcolor{tablepos}$+$0.004 & \cellcolor{tableneg}$-$0.006 & \cellcolor{tableneg}$-$0.006 & \cellcolor{tablepos}$+$0.027 & \cellcolor{tablepos}$+$0.024 & \cellcolor{tableneg}$-$0.001 & \cellcolor{tablepos}$+$0.006 & \cellcolor{tablepos}$+$0.011 & \cellcolor{tablepos}$+$0.017 \\
Wiki & \cellcolor{tablepos}$+$0.010 & 0.000 & \cellcolor{tableneg}$-$0.013 & \cellcolor{tablepos}$+$0.003 & \cellcolor{tableneg}$-$0.023 & \cellcolor{tablepos}$+$0.001 & \cellcolor{tableneg}$-$0.004 & \cellcolor{tablepos}$+$0.007 & \cellcolor{tablepos}$+$0.004 & \cellcolor{tableneg}$-$0.001 \\
Books & \cellcolor{tablepos}$+$0.005 & 0.000 & \cellcolor{tableneg}$-$0.006 & \cellcolor{tablepos}$+$0.002 & \cellcolor{tablepos}$+$0.017 & \cellcolor{tablepos}$+$0.003 & \cellcolor{tableneg}$-$0.003 & \cellcolor{tablepos}$+$0.011 & \cellcolor{tablepos}$+$0.001 & \cellcolor{tableneg}$-$0.010 \\
StackEx & \cellcolor{tablepos}$+$0.007 & \cellcolor{tablepos}$+$0.002 & \cellcolor{tableneg}$-$0.005 & 0.000 & \cellcolor{tableneg}$-$0.021 & \cellcolor{tablepos}$+$0.005 & \cellcolor{tablepos}$+$0.001 & \cellcolor{tablepos}$+$0.009 & 0.000 & \cellcolor{tablepos}$+$0.009 \\
arXiv & \cellcolor{tableneg}$-$0.002 & \cellcolor{tableneg}$-$0.002 & \cellcolor{tableneg}$-$0.001 & \cellcolor{tableneg}$-$0.004 & \cellcolor{tableneg}$-$0.059 & \cellcolor{tableneg}$-$0.003 & \cellcolor{tablepos}$+$0.005 & \cellcolor{tableneg}$-$0.009 & \cellcolor{tableneg}$-$0.003 & \cellcolor{tableneg}$-$0.008 \\
Code & \cellcolor{tablepos}$+$0.001 & \cellcolor{tableneg}$-$0.001 & \cellcolor{tableneg}$-$0.011 & \cellcolor{tableneg}$-$0.005 & \cellcolor{tableneg}$-$0.039 & \cellcolor{tablepos}$+$0.006 & \cellcolor{tablepos}$+$0.005 & \cellcolor{tablepos}$+$0.005 & \cellcolor{tablepos}$+$0.004 & \cellcolor{tablepos}$+$0.014 \\
\bottomrule
\end{tabular}

\caption{Fine-tuned gaps of the group orderings against the shuffle at 76M under the fixed rate.}
\label{tab:gap_matrix_76m}
\end{table*}

\begin{table*}[tp]
\centering
\small
\small
\begin{tabular}{lrrrrrrrrrr}
\toprule
Ending & MNLI & QQP & SST-2 & QNLI & CoLA & STS-B & \shortstack{arXiv\\topic} & BoolQ & SciCite & \shortstack{defect\\detection} \\
\midrule
Web & \cellcolor{tableneg}$-$0.002 & 0.000 & \cellcolor{tablepos}$+$0.013 & \cellcolor{tableneg}$-$0.005 & \cellcolor{tableneg}$-$0.011 & \cellcolor{tableneg}$-$0.016 & \cellcolor{tableneg}$-$0.005 & \cellcolor{tableneg}$-$0.025 & \cellcolor{tablepos}$+$0.006 & \cellcolor{tableneg}$-$0.030 \\
Wiki & \cellcolor{tableneg}$-$0.003 & \cellcolor{tableneg}$-$0.003 & \cellcolor{tablepos}$+$0.003 & \cellcolor{tablepos}$+$0.008 & \cellcolor{tableneg}$-$0.032 & \cellcolor{tableneg}$-$0.002 & \cellcolor{tableneg}$-$0.003 & \cellcolor{tablepos}$+$0.005 & \cellcolor{tableneg}$-$0.006 & \cellcolor{tablepos}$+$0.001 \\
Books & 0.000 & \cellcolor{tableneg}$-$0.002 & \cellcolor{tableneg}$-$0.005 & \cellcolor{tablepos}$+$0.001 & \cellcolor{tablepos}$+$0.052 & \cellcolor{tableneg}$-$0.012 & \cellcolor{tableneg}$-$0.004 & \cellcolor{tableneg}$-$0.002 & \cellcolor{tableneg}$-$0.006 & \cellcolor{tableneg}$-$0.018 \\
StackEx & \cellcolor{tablepos}$+$0.002 & \cellcolor{tableneg}$-$0.001 & \cellcolor{tablepos}$+$0.002 & \cellcolor{tablepos}$+$0.008 & \cellcolor{tableneg}$-$0.064 & \cellcolor{tableneg}$-$0.014 & \cellcolor{tableneg}$-$0.003 & \cellcolor{tableneg}$-$0.005 & \cellcolor{tablepos}$+$0.001 & \cellcolor{tablepos}$+$0.003 \\
arXiv & \cellcolor{tableneg}$-$0.003 & \cellcolor{tableneg}$-$0.002 & \cellcolor{tablepos}$+$0.009 & \cellcolor{tablepos}$+$0.003 & \cellcolor{tableneg}$-$0.072 & \cellcolor{tableneg}$-$0.006 & \cellcolor{tableneg}$-$0.003 & \cellcolor{tableneg}$-$0.015 & \cellcolor{tableneg}$-$0.009 & \cellcolor{tableneg}$-$0.009 \\
Code & \cellcolor{tableneg}$-$0.003 & \cellcolor{tableneg}$-$0.007 & \cellcolor{tableneg}$-$0.018 & \cellcolor{tablepos}$+$0.002 & \cellcolor{tableneg}$-$0.124 & \cellcolor{tableneg}$-$0.008 & \cellcolor{tableneg}$-$0.003 & \cellcolor{tableneg}$-$0.011 & \cellcolor{tableneg}$-$0.008 & \cellcolor{tableneg}$-$0.011 \\
\bottomrule
\end{tabular}

\caption{Fine-tuned gaps of the group orderings against the shuffle at 150M under the fixed rate.}
\label{tab:gap_matrix_150m}
\end{table*}

\paragraph{Seed Averaging Across Sizes}
These correlations do not establish a trend with size.
The 19M moved-block fine-tuned value of $+0.431$ has five runs behind every gap cell and a seven-seed baseline, whereas every cell at the larger sizes has one run against one, which leaves more noise in each cell.
Computed one seed at a time, the 19M within-task correlation runs from $+0.011$ to $+0.449$ with a mean of $+0.292$.
The 76M estimate exceeds two of those five values and the 150M estimate exceeds four.
Compared like for like, the 76M estimate therefore falls inside that single-run distribution and the 150M estimate near its top.
Both estimates also lie closer to $+0.431$ than the single-seed mean.

\paragraph{Fine-Tuning Noise}
One run per cell is the main limit at these sizes, so SciCite is fine-tuned twice from every 76M and 150M checkpoint at the fixed rate to measure the noise that a single fine-tuning leaves.
Across those 14 pairs the two scores differ by $0.0057$ macro F1 on average and by $0.0141$ at most, against a range across the seven orderings of $0.0140$ at 76M and $0.0154$ at 150M.
A single-run SciCite gap is therefore the size of the noise in measuring it again.

\section{Detailed Limitations}
\label{app:limitations}

\paragraph{Training and Measurement}
Beyond the training regime that the Limitations section describes, the rebalanced and repeat-spacing orderings repeat chunks within one run, so with them we measure the spacing of repeated chunks and not a second epoch.
All six sources are single-domain collections.
The technical side has one code collection and one collection of scientific abstracts, and no source is conversational, multilingual, legal or clinical.
The results therefore transfer to a different domain set only by assumption.
Held-out loss is measured on the leading 128 chunks of each domain's held-out split (\cref{app:evaluation}).
The spacing effects are $0.012$ and $0.019$ in magnitude.
They exceed the variation between that window and the full split across orderings, a standard deviation of $0.0080$, but they are of the same order of magnitude.
The block effects are far larger.

\paragraph{Alignment}
The final losses of the two domains in each group correlate at 0.95 to 0.99 across the six orderings (\cref{app:statistics}), which limits how precisely a task's response can be attributed to an individual domain.
The dependence was estimated on six orderings that the gap matrices reuse, since the shuffle is every baseline and largest-first is both the code-ending member and every tail's parent.
The relabeling null therefore treats prediction and outcome as more independent than they are.
A moved block changes three things together, the ending domain, the length of the final block and every preceding position.
The final block runs from 89,187 chunks for code to 1,141,593 for web.
Every tail, in contrast, holds 89,088 chunks and keeps the preceding order.
A disagreement between the two treatments therefore does not identify which of these changes acted.
Under fine-tuning, unigram similarity correlates with the gap matrices somewhat more weakly than the dependence does, so the fine-tuned alignment does not separate an effect of shared vocabulary from a broader effect of the ending domain.
Under the frozen evaluation, however, the correlation of unigram similarity is much weaker (\cref{app:results-alignment}).

\paragraph{Downstream Evaluations}
Under the fixed rate every ordering is fine-tuned at one learning rate (\cref{app:evaluation}), so a gap under it can be larger or smaller than one under a per-ordering search.
The fixed rate also hides any difference in the rate an ordering prefers.
The head of the frozen evaluation trains at one seed and stops early on the split its score is reported on, so its own variation and that selection enter every frozen gap.
Under the three-rate search and under the frozen evaluation the CoLA code-ending gap does not survive a Holm correction across the six tasks.
Under the four-rate search no fine-tuned code-ending gap survives it (\cref{app:results-downstream}).
The tails were compared for one parent ordering on MNLI, SST-2 and CoLA, without correction across tasks.
Only the comparison between the two tails holds the amount of training fixed.

\paragraph{Larger Sizes}
A second fine-tuning of SciCite from the same 76M and 150M checkpoints moved its score by as much as the range across orderings at those sizes, so a single fine-tuning per checkpoint adds noise as large as the differences between orderings (\cref{app:results-alignment}).
The same corpus is trained once at every size, giving 115, 29 and 15 tokens per parameter at 19M, 76M and 150M.
Added capacity and an earlier point on the training curve therefore change together.
As a result, a weaker effect at a larger size cannot be traced to either cause.

\section{Reproducibility Statement}
\label{sec:reproducibility}

We do not release code, data or checkpoints.
A rebuild can follow the appendices, which give the source collection and revision behind each domain and the construction of every corpus (\cref{app:corpus}), the definition of every ordering and the order check (\cref{app:orderings}), the fine-tuning and frozen protocols (\cref{app:evaluation}) and every statistical test (\cref{app:statistics}).
For every evaluation under the four-rate search and the fixed rate, we pin each dataset to one revision.
For the evaluations under the three-rate search, we load each dataset at its current hub revision, so their absolute scores are not reproducible bit for bit.
Reproducing this work therefore means rebuilding the corpus from the identifiers of \cref{app:corpus} and retraining.

\section{Compute}
\label{app:record}

Every run trained on one host of eight NVIDIA A100 GPUs with 40 GB of memory each.
\Cref{tab:compute} gives the device-hours by model size, divided into training and evaluation, with a total of 1,169 to 1,185 device-hours.
Training hours are each run's own device time.
Evaluation hours are the fine-tuning and frozen-evaluation jobs, logged where a job recorded its runtime and otherwise estimated at a fixed rate per job.
The 50 frozen evaluations of the domain tails and moved-block orderings recorded no runtime, so their 10.34 device-hours are such an estimate.
At 19M, we have no per-job log of the fine-tuning under the three-rate search for the eight orderings of the domain-imbalanced and rebalanced corpora.
Its share is therefore estimated, and the 19M evaluation and total are ranges.
The two larger sizes share one row because they were evaluated in shared jobs.

\begin{table}[htbp]
\centering
\footnotesize
\setlength{\tabcolsep}{2pt}
\begin{tabular}{lrrrr}
\toprule
Size & Runs & Training & Evaluation & Total \\
\midrule
19M & 205 & 340 & 640 to 656 & 980 to 996 \\
76M and 150M & 14 & 101 & 88 & 189 \\
\midrule
all sizes & 219 & 441 & 728 to 744 & 1,169 to 1,185 \\
\bottomrule
\end{tabular}

\caption{Device-hours by model size.} %
\label{tab:compute}
\end{table}

\end{document}